\documentclass{article}

\PassOptionsToPackage{numbers, compress}{natbib}

 \usepackage[main, final]{neurips_2026}

\usepackage[utf8]{inputenc} 
\usepackage[T1]{fontenc}    
\usepackage{hyperref}       
\usepackage{url}            
\usepackage{booktabs}       
\usepackage{amsfonts}       
\usepackage{nicefrac}       
\usepackage{microtype}      
\usepackage[table,dvipsnames]{xcolor}       

\usepackage{graphicx}
\usepackage{subcaption}
\usepackage{tikz}
\usetikzlibrary{calc}
\usepackage{newfloat}
\usepackage{placeins}
\DeclareFloatingEnvironment[
          	fileext=los,
          	name=Exhibit,
]{exhibit}
\usepackage[normalem]{ulem}
\usepackage{algorithm}
\usepackage{algpseudocode}
\usepackage{amsmath}
\usepackage{amssymb}
\usepackage[]{cleveref}

\renewenvironment{quote}
  {\list{}{\leftmargin=0.25cm \rightmargin=0.25cm}%
   \item\relax}
  {\endlist}

\usetikzlibrary{shapes.geometric,shapes.misc,arrows.meta,calc,positioning}

\definecolor{lpInk}{HTML}{1A2721}
\definecolor{lpMuted}{HTML}{55645B}
\definecolor{lpEdge}{HTML}{5F6F66}
\definecolor{lpGreen}{HTML}{2E5B48}
\definecolor{lpGreenFill}{HTML}{E3ECE5}
\definecolor{lpGold}{HTML}{8E6512}
\definecolor{lpGoldFill}{HTML}{F4ECD5}
\definecolor{lpBlue}{HTML}{2D5C8A}
\definecolor{lpBlueFill}{HTML}{E2EAF4}
\definecolor{lpRed}{HTML}{9E3B2A}
\definecolor{lpRedFill}{HTML}{F5E3DD}

\tikzset{
  lp/.style={font=\footnotesize, text=lpInk},
  lp sub/.style={font=\scriptsize, text=lpMuted},
  lp step/.style={lp, draw=lpInk, line width=0.6pt, fill=white, align=center,
    minimum height=0.95cm, inner sep=3pt},
  lp check/.style={lp, diamond, aspect=1.9, draw=lpGreen, fill=lpGreenFill,
    line width=0.7pt, align=center, inner sep=0.5pt},
  lp choice/.style={lp, rectangle, rounded corners=4pt, draw=lpGold, fill=lpGoldFill,
    line width=0.7pt, align=center, minimum height=0.95cm, inner sep=3pt},
  lp pill/.style={lp, rounded rectangle, align=center, line width=0.7pt,
    minimum height=0.95cm, inner xsep=5pt},
  lp start/.style={lp pill, draw=lpGreen, fill=lpGreen, text=white},
  lp win/.style={lp pill, draw=lpBlue, fill=lpBlueFill},
  lp lose/.style={lp pill, draw=lpRed, fill=lpRedFill},
  lp arr/.style={-{Stealth[length=5pt,width=4pt]}, draw=lpEdge, line width=0.7pt},
  lp lbl/.style={font=\scriptsize\itshape, text=lpMuted, inner sep=2pt},
  lp tile/.style={draw=lpGreen, line width=0.5pt, fill=white, rounded corners=1pt,
    minimum width=0.36cm, minimum height=0.38cm, inner sep=0pt,
    font=\footnotesize, text=lpInk},
}

\title{\textbf{Outbidding and Outbluffing Elite Humans: Mastering Liar’s Poker via Self-Play and Reinforcement Learning}}

\author{%
  Richard~Dewey$^{1}$\thanks{Corresponding author: \texttt{rich@allometrylabs.com}} \quad
  J\'anos~Boty\'anszki$^{1}$ \quad
  Ciamac~C.~Moallemi$^{2}$ \quad
  Andrew~T.~Zheng$^{3}$ \\
  $^{1}$Allometry Labs \quad
  $^{2}$Columbia Business School \quad
  $^{3}$UBC Sauder School of Business \\
  {\small \texttt{\{rich,janos\}@allometrylabs.com}, \texttt{ciamac@gsb.columbia.edu}, \texttt{andrew.zheng@sauder.ubc.ca}}
}

\begin{document}

\maketitle

\begin{abstract}
  AI researchers have long focused on poker-like games as a testbed for environments characterized by multi-player dynamics, imperfect information, and reasoning under uncertainty. While recent breakthroughs have matched elite human play at no-limit Texas hold'em (NLTH), the multi-player dynamics are subdued: most hands converge to only two players engaged through multiple rounds of bidding. In this paper, we present Solly, the first AI agent to achieve elite human play in Liar’s Poker, a game characterized by continuous multi-player engagement, independent hand distributions, and a unique rebid feature that encourages bluffing. We trained Solly using self-play by extending Regularized Nash Dynamics (R-NaD), a model-free, actor-critic, deep reinforcement learning algorithm with zero test-time compute -- the first demonstration that regularized self-play policy-gradient methods can play competitively with elite humans in imperfect-information games with three or more players. Solly learned advanced bidding strategies, exhibited strong performance against learned best response agents, and played at an elite human-level in heads-up and multi-player Liar’s Poker.
\end{abstract}

\section{Introduction}

Games are a popular testing ground for advancing and evaluating machine intelligence. The frontier has progressed from perfect-information two-player games such as chess and Go \citep{campbell2002deep, silver2016mastering}, to games with hidden information and chance, such as Stratego \citep{Stratego}, and most recently to games with three or more players \citep{brown2019pluribus, li2020suphx, diplomacy2022}. Multi-player games are increasingly relevant to industrial practice as multi-agent AI systems become widespread, for example in negotiating \citep{abdelnabi2024negotiation}, bidding \citep{chen2024aucarena}, or setting prices \citep{fish2024collusion} on behalf of different principals. 

Games with three or more players are fundamentally hard: unlike two-player zero-sum games, no general self-play method is guaranteed to converge to a Nash equilibrium, and even a Nash policy may not guarantee its equilibrium payoff unless every opponent plays the same equilibrium \citep{ShohamLeytonBrown09}. As a result, the methods used to train agents for such games contrast sharply with those used for one and two-player settings. Reinforcement learning (RL, e.g., from human feedback \citep{ouyang2022rlhf} or verifiable rewards \citep{deepseek2025r1}) is de rigueur for single agents, and has been successfully extended to two-player games via self-play \citep{spiral2025, rudolph2026reevaluating}. In contrast, in 3+ player settings the literature has largely eschewed self-play RL: each of the systems cited above relies on either test-time search or human data, and none trains its policy by self-play policy gradient alone. The question of whether simple self-play policy gradient methods can compete with expert humans remains untested at scale.

In this work, we use Liar's Poker as a testbed for training agents to play multi-player, imperfect information games. Three properties make it a good instrument. First, it is persistently multi-player. Every player acts in every round, so no hand reduces to a two-player subgame; in contrast, the more widely studied NLTH degenerates into 2-player scenarios in a large fraction of hands. Second, it is configurable. Hand size, digit alphabet, and player count can be varied independently, yielding instances from $10^8$ to more than $10^{300}$ information sets and a twenty-fold range of action-space sizes (Appendix~\ref{appx:state_space}); we exploit this to separate the effect of player count from the effect of scale, and also to compute exact exploitability scores for small instances. Third, it has elite human players. The game has a long history in finance, where market participants have played it for tens of thousands of dollars, regard it as training for bidding under uncertainty in settings such as auctions for spectrum rights, electricity, and government bonds, and see it as exposing the decision-making biases described in \citet{tversky1974judgment}. Michael Lewis' \textit{Liar's Poker} \citep{lewis1989liars} describes the high-stakes competitive games that were played on Wall Street in the 1980s; we tested our agents against some of the best players of this era. We provide their biographies in Appendix \ref{appx:players}.

We investigate two research questions: first, can simple self-play policy gradient methods like Regularized Nash Dynamics (R-NaD) \citep{rnad-perolat21a} generalize to games with three or more players? Second, can these methods scale to large-scale problem instances, with large action spaces? We answer these questions by evaluating the performance of trained agents in play against elite humans, as well as against best response agents. We show that, with minimal modification, R-NaD is able to learn to play a small-scale variant of 3-player Liar's Poker at an elite human level, despite the lack of theoretical guarantees. However, as we scale the size of the action and state spaces, R-NaD becomes increasingly exploitable even in two-player games, and fails outright at full scale. We isolate the mechanism to the variance of R-NaD's update, which grows with the size of the action space and without bound near equilibrium, and identify a minimal set of modifications which, with no search or human data, yield human level performance on the full 5-player game typically played by humans. We call our agents Solly, to our knowledge the first AI to play Liar’s Poker at an elite human level, and refer to the reduced-scale and full-scale versions as Solly-A and Solly-B. Our code is available at \url{https://github.com/raposa-research/allometry-labs-liars-poker}.\par\vspace{0pt plus 1fill}

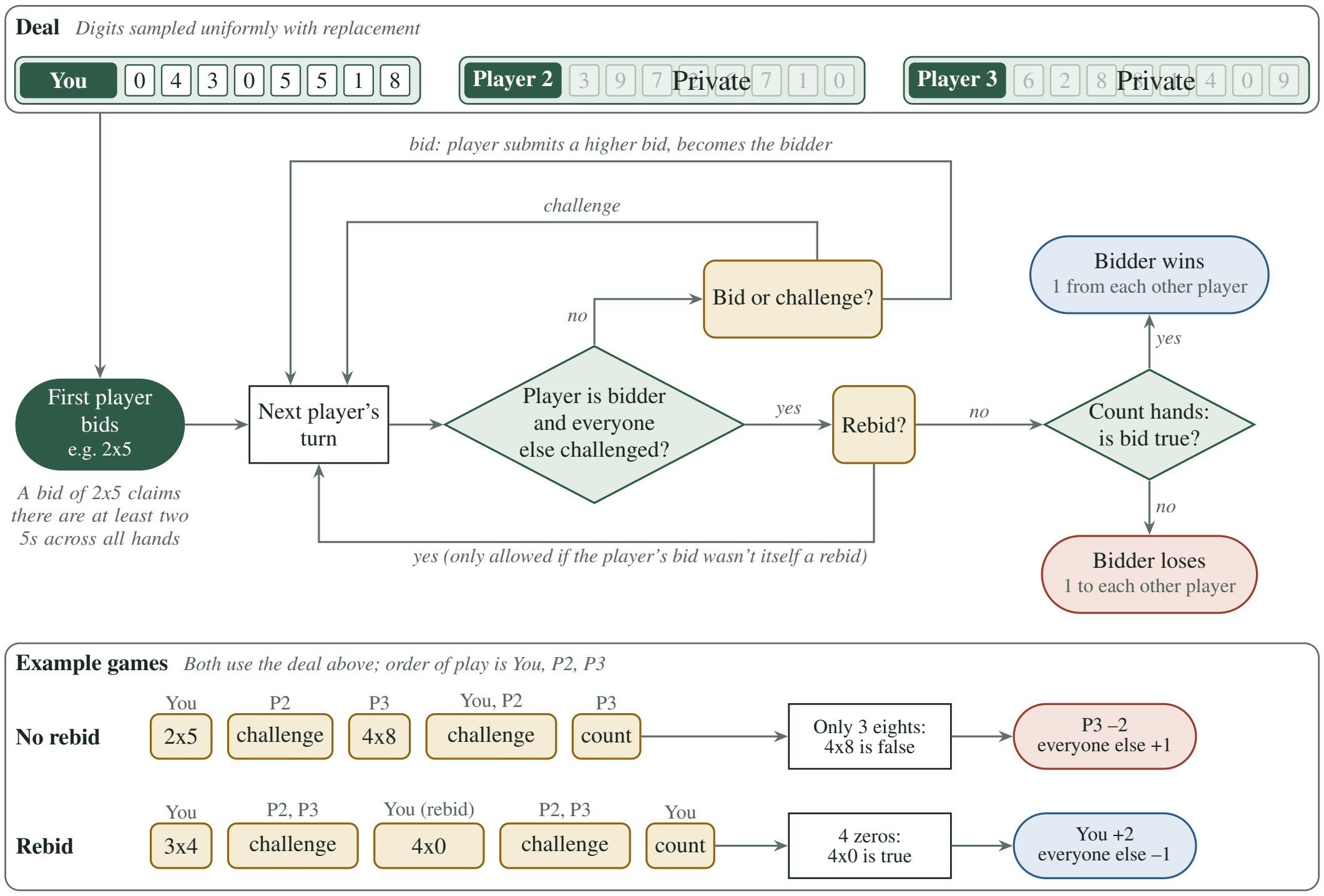
\begin{figure}[t]
    \centering

\resizebox{\linewidth}{!}{%
\begin{tikzpicture}

\def\handW{5.0}\def\handGap{0.485}\def\handY{4.25}
\draw[draw=lpEdge, line width=0.6pt, fill=white, rounded corners=5pt]
  (-0.12,3.85) rectangle (16.09,5.17);
\node[anchor=west, font=\footnotesize\bfseries, text=lpInk, inner sep=0pt]
  (dealtitle) at (0.0,4.91) {Deal};
\node[anchor=base west, font=\scriptsize\itshape, text=lpMuted, inner sep=0pt]
  at ($(dealtitle.base east)+(0.18,0)$) {Digits sampled uniformly with replacement};

\newcommand{\lphand}[4]{%
  \pgfmathsetmacro{\hx}{#1*(\handW+\handGap)}
  \draw[draw=lpGreen, line width=0.6pt, fill=lpGreenFill, rounded corners=3pt]
    (\hx,\handY-0.29) rectangle ++(\handW,0.58);
  \node[fill=lpGreen, rounded corners=2pt, minimum width=1.2cm, minimum height=0.44cm,
        inner sep=0pt, font=\footnotesize\bfseries, text=white]
    at (\hx+0.66,\handY) {#2};
  \begin{scope}[opacity=#4]
    \foreach \d [count=\j from 0] in {#3} {
      \node[lp tile] at (\hx+1.54+\j*0.45,\handY) {\d};
    }
  \end{scope}
}
\lphand{0}{You}{0,4,3,0,5,5,1,8}{1}
\lphand{1}{Player 2}{3,9,7,2,6,7,1,0}{0.3}
\lphand{2}{Player 3}{6,2,8,8,1,4,0,9}{0.3}
\foreach \i in {1,2} {
  \pgfmathsetmacro{\px}{\i*(\handW+\handGap)+3.115}
  \node[font=\normalsize, text=lpInk] at (\px,\handY) {Private};
}

\node[lp start] (first) at (1.05,0)
  {First player\\bids\\[-1pt]{\scriptsize e.g.\ 2x5}};
\node[lp lbl, below=3pt of first, align=center, text width=2.3cm]
  {A bid of 2x5 claims there are at least two 5s across all hands};
\node[lp step] (turn) at (3.75,0) {Next player's\\turn};
\node[lp check] (all) at (7.15,0) {Player is bidder \\ and everyone \\ else challenged?};
\node[lp choice] (raise) at (9.6,1.55)
  {Bid or challenge?};
\node[lp choice] (rebid) at (10.6,0) {Rebid?};
\node[lp check] (count) at (14.0,0) {Count hands:\\is bid true?};
\node[lp win] (win) at (14.0,1.85)
  {Bidder wins\\[-1pt]{\scriptsize\color{lpMuted} 1 from each other player}};
\node[lp lose] (lose) at (14.0,-1.85)
  {Bidder loses\\[-1pt]{\scriptsize\color{lpMuted} 1 to each other player}};

\draw[lp arr] (1.05,3.85) -- (first.north);
\draw[lp arr] (first) -- (turn);
\draw[lp arr] (turn) -- (all);
\draw[lp arr] (all.north) |- node[lp lbl, pos=0.3, left] {no} (raise.west);
\draw[lp arr] ([xshift=3mm]raise.north) -- ([xshift=3mm]raise.north |- 0,2.5)
  -- node[lp lbl, above] {challenge}
  ([xshift=3.5mm]turn.north |- 0,2.5) -- ([xshift=3.5mm]turn.north);
\draw[lp arr] (raise.east) -- (raise.east -| 11.55,0) -- (11.55,3.25)
  -- node[lp lbl, above] {bid: player submits a higher bid, becomes the bidder}
  ([xshift=-3.5mm]turn.north |- 0,3.25) -- ([xshift=-3.5mm]turn.north);
\draw[lp arr] (all.east) -- node[lp lbl, above] {yes} (rebid.west);
\coordinate (bottom) at (0,-1.45);
\draw[lp arr] (rebid.south) -- (rebid.south |- bottom)
  node[lp lbl, below left] {yes (only allowed if the player's bid wasn't itself a rebid)}
  -- (turn.south |- bottom) -- (turn.south);
\draw[lp arr] (rebid.east) -- node[lp lbl, above] {no} (count.west);
\draw[lp arr] (count.north) -- node[lp lbl, right] {yes} (win.south);
\draw[lp arr] (count.south) -- node[lp lbl, right] {no} (lose.north);

\tikzset{
  lp act/.style={lp choice, minimum height=0.55cm, minimum width=0.75cm,
    inner xsep=3pt, inner ysep=1pt, rounded corners=3pt},
  lp who/.style={font=\scriptsize, text=lpMuted, inner sep=1pt},
  lp res/.style={lp step, minimum height=0.8cm, font=\scriptsize, inner sep=2pt},
  lp row/.style={font=\footnotesize\bfseries, text=lpInk, anchor=west, inner sep=0pt},
}
\draw[draw=lpEdge, line width=0.6pt, fill=white, rounded corners=5pt]
  (-0.12,-5.75) rectangle (16.09,-2.7);
\node[anchor=west, font=\footnotesize\bfseries, text=lpInk, inner sep=0pt]
  (gamestitle) at (0.0,-2.96) {Example games};
\node[anchor=base west, font=\scriptsize\itshape, text=lpMuted, inner sep=0pt]
  at ($(gamestitle.base east)+(0.18,0)$) {Both use the deal above; order of play is You, P2, P3};

\node[lp row] at (0.0,-3.85) {No rebid};
\node[lp act, label={[lp who]above:You}] (a1) at (2.05,-3.85) {2x5};
\node[lp act, right=0.18 of a1, label={[lp who]above:P2}] (a2) {challenge};
\node[lp act, right=0.18 of a2, label={[lp who]above:P3}] (a3) {4x8};
\node[lp act, right=0.18 of a3, minimum width=1.6cm, label={[lp who]above:You, P2}] (a4) {challenge};
\node[lp act, right=0.18 of a4, label={[lp who]above:P3}] (a5) {count};
\node[lp res, minimum width=2.0cm] (a6) at (a5 -| 10.55,0) {Only 3 eights:\\[-1pt]4x8 is false};
\node[lp lose, minimum height=0.8cm, font=\scriptsize, minimum width=2.6cm] (a7) at (a5 -| 13.45,0) {P3 --2\\[-1pt]everyone else +1};
\draw[lp arr] (a5) -- (a6);
\draw[lp arr] (a6) -- (a7);

\node[lp row] at (0.0,-5.2) {Rebid};
\node[lp act, label={[lp who]above:You}] (b1) at (2.05,-5.2) {3x4};
\node[lp act, right=0.18 of b1, minimum width=1.6cm, label={[lp who]above:P2, P3}] (b2) {challenge};
\node[lp act, right=0.18 of b2, minimum width=1.35cm, label={[lp who]above:You (rebid)}] (b3) {4x0};
\node[lp act, right=0.18 of b3, minimum width=1.6cm, label={[lp who]above:P2, P3}] (b4) {challenge};
\node[lp act, right=0.18 of b4, label={[lp who]above:You}] (b5) {count};
\node[lp res, minimum width=2.0cm] (b6) at (b5 -| 10.55,0) {4 zeros:\\[-1pt]4x0 is true};
\node[lp win, minimum height=0.8cm, font=\scriptsize, minimum width=2.6cm] (b7) at (b5 -| 13.45,0) {You +2\\[-1pt]everyone else --1};
\draw[lp arr] (b5) -- (b6);
\draw[lp arr] (b6) -- (b7);

\end{tikzpicture}%
}
\caption{Liar's Poker is a sequential, multi-player imperfect information game with player engagement throughout each round. Hands of digits are dealt at the start of each round. Players then take turns in a fixed order that loops around the table (You, P2, P3, You, \ldots), each either challenging the standing bid or making a higher bid: one with a greater count, or the same count and a higher digit (e.g., 2x5 can be raised to 2x6 or 3x1). The ``bidder'' is the player who made the current high bid. Play continues around the loop until all opponents challenge the standing bid. The rebidding feature encourages for bluffing. In configurations with 3 or more players, the payoff structure is asymmetric, as demonstrated by the sample games in the bottom panel.
}
    \label{fig:lp_table}
\end{figure}

\section{Liar's Poker}
\label{sec:lp}

Figure \ref{fig:lp_table} visualizes a Liar's Poker game. In each round of Liar's Poker, players are dealt a private hand of digits. The objective is to make bids for the total number of one of the digits across all player hands. A player might bid ``four 2s'' if they believe a total count of the digit 2 among all players is at least four. Subsequent players can either challenge this bid or submit a higher bid. Bids are ordered lexicographically by count, then digit: a bid is higher if it has a greater count (e.g. ``five 1s''), or the same count and a higher digit (e.g. ``four 3s''). When all players have challenged a bid, the bidder has the option to either end the round or to submit a rebid. Any original bid may be rebid once if challenged by all opponents; the round ends if all opponents challenge the rebid instead of raising. Once a round ends, digits are counted and the bidder receives 1 unit of reward from each player if their bid was correct or pays out 1 unit to each player otherwise -- an asymmetric reward structure in the multi-player setting. Appendix \ref{appx:lp_rules} provides a formal description of these rules.

The rebid mechanism is thought to be unique among poker-style games. Having the option to rebid is particularly valuable when a player has a strong hand. For example, a player bidding on the digit 2 as a bluff can probe to see if other players have 2s or are strong in a different digit. In the event the bid on 2s is challenged, the player can then increase the bid to another digit, which often has a destabilizing effect on other players by signaling that the first bid might have been a bluff. Alternatively, if a player has a weak hand and is quickly challenged by other players, the rebid can give them an option to try another digit that opponents might feel less comfortable challenging and thereby escape a losing bid.

We will use the notation ``$H$x$D\ N$-player'' to denote a configuration of Liar's Poker with $H$ digits per player, $D$ digit cardinality, and $N$ players. For example, 8x10 2-player refers to a heads-up game in which each player's hand contains 8 digits that can range from 0-9, while a 3x3 3-player refers to a game with 3 players whose 3 digits are randomly pulled from the set $\{$1, 2, 3$\}$. We refer to 8x10 multi-player ($\ge3$ players) configurations as the full game version and all others as reduced-format.

\section{Related Work}
\label{sec:related}

Liar's Poker is most similar to Dudo, a dice game believed to originate from the Inca Empire in the 15th century. It features the same bidding structure but differs from Liar's Poker in a few ways: Dudo's challenge rules are simpler (there is no rebid and a single challenge ends the round), the rounds are episodic (the number of dice decreases as the multiple rounds are played), and the 1 digit is a wild rank. Variants of Dudo include Liar's Dice, Call My Bluff, and Bluff. Dudo was approximately solved in the 2-player setting with a variant of CFR by \citet{neller2012}, who handle the extensive state space via abstraction using imperfect recall and introduce the Fixed-Strategy Iteration variant of CFR; they arrive at an approximate solution for the full 2-player game with five dice per player. \citet{gendre2019dudo} explored playing multi-player Dudo with CFR. In that work, they played a single round and evaluated against a generic baseline rather than human players. 

\textbf{Multi-player imperfect-information games.} Examples of successful implementations include Pluribus \citep{brown2019pluribus}, combining CFR with abstraction and test-time search; Cicero \citep{diplomacy2022}, which learns from human game data and uses test-time search; and Suphx \citep{li2020suphx} and Meowjong \citep{zhao2022mahjong}, which train on expert data before improving by self-play, with Suphx additionally using oracle access to hidden state during training and test-time policy adaptation. Dota~2 \citep{berner2019dota} scaled PPO self-play to a multi-player setting, although Dota is ultimately a two-team zero-sum game and retains much of the two-player structure. Agents trained from scratch by self-play policy gradient in genuinely multi-player games do exist: \citet{charlesworth2018} trains PPO over the full enumerated action space of four-player Big~2, and \citet{shi2022} train an actor-critic with a perfect-information critic, by self-play against a lagged copy of itself, for six-player limit Texas hold'em. Neither reports exploitability; Big~2 was evaluated only in a handful of games against amateur players, and \citet{shi2022} report no human evaluation at all, so the strength of these agents is hard to assess. Our agents are likewise trained tabula rasa with no privileged information, or test-time compute, but are evaluated against both best responses and identified elite players. Our human evaluation follows the Pluribus design, controlled play against identified elite players, at a smaller sample size.

\textbf{Regularized self-play policy gradient.} Solly is based on R-NaD \citep{rnad-perolat21a}, the regularized self-play policy optimization method behind DeepNash \citep{Stratego}. Recent work finds that PPO with strong entropy regularization matches or outperforms R-NaD, NFSP, PSRO, a deep CFR variant on standard benchmarks \citep{rudolph2026reevaluating}, and that replacing R-NaD's NeuRD update with a PPO update improves performance in larger games \citep{yu2025nashpg}. All of this work concerns two-player zero-sum games, where regularized dynamics have convergence guarantees; we ask whether the same methods work when those guarantees are absent. Closest to our analysis, \citet{morrillInterpolatingSoftmaxPolicy2022} observe that the Monte Carlo NeuRD update retains an importance correction that softmax policy gradient does not. We show that this correction is the binding constraint at scale: its variance grows with the size of the action space and without bound near equilibrium, and dropping it, together with an entropy bonus, is the minimal change that takes R-NaD from failure to elite-level play on the full game. \citet{yu2025nashpg} attribute the gains of PPO over NeuRD to ``a substantially more mature set of algorithmic stabilizations''; our results isolate variance reduction as the mechanism. Magnetic mirror descent (MMD) \citep{sokota2023unified} faces the same importance correction, and its practical variant likewise drops it in favor of PPO with an entropy bonus, without identifying variance as the reason.

\section{Methodology}
\label{sec:methodology}

In this work, we study a self-play policy gradient method, Regularized Nash Dynamics \citep[R-NaD;][]{rnad-perolat21a}. The simplicity and general applicability of such methods in large-scale learning and the size of action and state spaces in full scale Liar’s Poker (see Appendix \ref{appx:state_space}) makes R-NaD an ideal algorithm. R-NaD implements follow the regularized leader (FoReL) dynamics with an additional regularization term on the game reward to train agents to play sequential, imperfect information games, providing strong guarantees on convergence to Nash equilibrium in the 2-player setting. \citet{Stratego} combined R-NaD with a deep neural network architecture to build the DeepNash AI to play Stratego, a 2-player capture the flag board game. 

As shown in \citet{etessami2007complexity} and \citet{daskalakis2009computing}, computing a Nash equilibrium for three or more players is difficult and, in any case, does not provide the same worst-case guarantees as in the 2-player zero-sum setting \citep{ShohamLeytonBrown09}. While R-NaD does not guarantee convergence in a multi-player setting \citep{rnad-perolat21a}, the basic approach of regularized policy optimization via self-play generalizes naturally, and we adapt the two-player R-NaD implementation from OpenSpiel \citep{lanctot2019openspiel} to this end. To our knowledge, this is the first study of R-NaD's performance in a multi-player setting.

Throughout, we evaluate agents in two ways. First, since a Nash equilibrium is neither tractable to compute nor sufficient for strong play once there are three or more players, we measure exploitability directly: for a fixed Solly checkpoint we train a best-response (BR) agent, one per seat, to maximize its own reward against copies of Solly, and report Solly's average equity per hand against it: zero for an unexploitable policy, and more negative the more exploitable Solly is. The BR is itself a neural policy (trained with PPO; Appendix~\ref{appx:best_response}), so its gain is a lower bound on exploitability rather than a certificate, but it is available at every scale we study and is the measure we use to compare training recipes in this section. In the 3x3 2-player game, the game tree is small enough to compute exact exploitability \citep{rudolph2026reevaluating}, and we do so for the 3x3 2-player results we report, and also as a validation for our learned BRs (Appendix~\ref{appx:exact_exploitability}). Second, and primarily, we evaluate the final agents in controlled play against elite human players, following the design of \citet{brown2019pluribus}, and report win rate, dollars won, and an Elo-style rating (\cref{sec:evaluation}). In other work \citep{dewey2026beyond}, we also tested Solly against standard and reasoning LLMs and found it exhibited strong performance. 

The two questions posed in the introduction organize the remainder of this section. Solly-A (\cref{sec:method_3x3}) asks whether R-NaD generalizes to three or more players; to separate the effect of player count from the effect of scale, we hold the format small and vary the number of players. Solly-B (\cref{sec:method_8x10}) asks whether the method then scales to the full 8x10 5-player game; we find that it does not without modification, and we identify why.

\paragraph{Notation.} At each information state $s$, the acting player chooses an action, according to distribution $\pi(a \mid s)$, from the set $\mathcal{A}$ of all bids plus challenge. Let $Q^{\pi}(s, a)$ and $V^{\pi}(s)$ denote the acting player's expected return after taking $a$ at $s$ and at $s$, respectively, when all players follow $\pi$, and $A^{\pi}(s, a) = Q^{\pi}(s, a) - V^{\pi}(s)$ denotes the advantage. 

\subsection{Solly-A: Reduced-format 3x3 Liar's Poker}
\label{sec:method_3x3}

To isolate the effect of player count, we begin with reduced-format configurations: 3x3 2-player, 3x3 3-player, and 5x5 2-player, which have on the order of $10^8$, $10^{16}$, and $10^{23}$ information sets respectively (Appendix~\ref{appx:state_space}). These are not small games: 3x3 3-player has roughly 100 times as many information sets as heads-up Limit Hold'Em ($\sim 10^{14}$ \citep{bowling2017}), and 5x5 2-player has several hundred times as many information sets as 2-player Dudo with five dice per player ($\sim 10^{20}$ \citep{neller2012}). 

For these configurations, our network consists of a simple, fully-connected MLP, which takes as input a fixed-size representation of the game state and outputs a vector of logits specifying a distribution over possible actions: either a feasible bid or a challenge. The MLP consists of a shared torso of two hidden layers with separate policy and value heads. We provide further details around the training configurations and compare the two multi-player approaches in Appendix~\ref{appx:training}.

We experiment with two multi-player generalizations of R-NaD: (1) a direct extension that preserves the regularization scaling and value network architecture of 2-player R-NaD and simply collects trajectories via self-play between $N$ players, and (2) an extension which scales the opponents' regularization terms by $-\frac{1}{N-1}$ to force each entropy window's regularized game to remain strictly zero-sum, and expands the value network to output one value per player position. Empirically, both methods produced the same long-term best response score.

Table~\ref{tab:results_summary} reports Solly-A's performance on reduced-format LP both against its BR and against elite humans. Overall, Solly-A loses between \$0.125 and \$0.169 per hand to its best response (exact in 3x3 2-player, learned otherwise), depending on game configuration, and plays at a level comparable to elite humans; we discuss the human evaluations in detail in Section~\ref{sec:evaluation}. Best response training details, including per-seat evaluations and learning curves, are in Appendix~\ref{appx:best_response}. In 3x3 2-player, where the game can be enumerated, Solly-A's exact exploitability is \$0.169 per hand, so the learned BR (\$0.115) recovers about two-thirds of the true exploitability. The reduced formats thus establish that R-NaD can extend to three players with essentially no modification, for sufficiently small games.\footnote{Another evaluation method was to play Solly-A against general-purpose LLMs. We report those results in Appendix~\ref{appx:llm}.}

\subsection{Solly-B: Complete 8x10 5-player Liar's Poker}
\label{sec:method_8x10}

We now turn to the second question: whether R-NaD scales to larger problem instances. Empirically, we find that the performance of vanilla R-NaD degrades sharply as we scale to larger hand lengths and digit alphabets: on the 8x10 5-player game we target, with an action space roughly 21x larger and roughly $10^{302}$ times as many information sets as the 3x3 2-player game, the same R-NaD recipe we used for Solly-A allows its best response agent to win 100\% of hands. Here we characterize the mechanism of this degradation -- variance that scales poorly as the action space grows, and as the policy approaches equilibrium -- and evaluate solutions.

First, to isolate the effect of scaling action space, consider augmenting the 3x3 2-player game with dummy actions, which when taken lose the round immediately. The augmented game retains the same equilibria (since dummy actions are always dominated) and state space. Figure~\ref{fig:neurd_vs_actions} shows that vanilla R-NaD's performance degrades sharply as we scale the number of dummy actions.

\begin{figure}[t]
\centering
\begin{subfigure}[t]{0.5\textwidth}
\centering
\captionsetup{width=0.95\linewidth}

\raisebox{-4.5pt}{
\begin{tikzpicture}[x=1pt,y=1pt]
\definecolor{fillColor}{RGB}{255,255,255}
\path[use as bounding box,fill=fillColor,fill opacity=0.00] (0,0) rectangle (195.13,173.45);
\begin{scope}
\path[clip] (  0.00,  0.00) rectangle (195.13,173.45);
\definecolor{fillColor}{RGB}{255,255,255}

\path[fill=fillColor] (  0.00,  0.00) rectangle (195.13,173.45);
\end{scope}
\begin{scope}
\path[clip] ( 33.94, 25.11) rectangle (190.63,168.95);
\definecolor{drawColor}{gray}{0.92}

\path[draw=drawColor,line width= 0.2pt,line join=round] ( 33.94, 40.71) --
	(190.63, 40.71);

\path[draw=drawColor,line width= 0.2pt,line join=round] ( 33.94, 77.26) --
	(190.63, 77.26);

\path[draw=drawColor,line width= 0.2pt,line join=round] ( 33.94,113.80) --
	(190.63,113.80);

\path[draw=drawColor,line width= 0.2pt,line join=round] ( 33.94,150.35) --
	(190.63,150.35);

\path[draw=drawColor,line width= 0.2pt,line join=round] ( 64.81, 25.11) --
	( 64.81,168.95);

\path[draw=drawColor,line width= 0.2pt,line join=round] (112.29, 25.11) --
	(112.29,168.95);

\path[draw=drawColor,line width= 0.2pt,line join=round] (159.77, 25.11) --
	(159.77,168.95);

\path[draw=drawColor,line width= 0.5pt,line join=round] ( 33.94, 58.98) --
	(190.63, 58.98);

\path[draw=drawColor,line width= 0.5pt,line join=round] ( 33.94, 95.53) --
	(190.63, 95.53);

\path[draw=drawColor,line width= 0.5pt,line join=round] ( 33.94,132.08) --
	(190.63,132.08);

\path[draw=drawColor,line width= 0.5pt,line join=round] ( 33.94,168.62) --
	(190.63,168.62);

\path[draw=drawColor,line width= 0.5pt,line join=round] ( 41.07, 25.11) --
	( 41.07,168.95);

\path[draw=drawColor,line width= 0.5pt,line join=round] ( 88.55, 25.11) --
	( 88.55,168.95);

\path[draw=drawColor,line width= 0.5pt,line join=round] (136.03, 25.11) --
	(136.03,168.95);

\path[draw=drawColor,line width= 0.5pt,line join=round] (183.51, 25.11) --
	(183.51,168.95);
\definecolor{drawColor}{RGB}{248,118,109}

\path[draw=drawColor,line width= 0.5pt,line join=round] ( 41.07,143.92) --
	( 88.55,130.69) --
	(136.03, 80.62) --
	(183.51, 31.64);
\definecolor{drawColor}{RGB}{0,186,56}

\path[draw=drawColor,line width= 0.5pt,line join=round] ( 41.07,136.75) --
	( 88.55,145.53) --
	(136.03,146.62) --
	(183.51,139.90);
\definecolor{drawColor}{RGB}{97,156,255}

\path[draw=drawColor,line width= 0.5pt,line join=round] ( 41.07,161.90) --
	( 88.55,162.41) --
	(136.03,161.46) --
	(183.51,161.24);
\definecolor{fillColor}{RGB}{248,118,109}

\path[fill=fillColor] ( 41.07,143.92) circle (  1.90);

\path[fill=fillColor] ( 88.55,130.69) circle (  1.90);

\path[fill=fillColor] (136.03, 80.62) circle (  1.90);

\path[fill=fillColor] (183.51, 31.64) circle (  1.90);
\definecolor{fillColor}{RGB}{0,186,56}

\path[fill=fillColor] ( 41.07,139.70) --
	( 43.62,135.28) --
	( 38.51,135.28) --
	cycle;

\path[fill=fillColor] ( 88.55,148.48) --
	( 91.10,144.05) --
	( 85.99,144.05) --
	cycle;

\path[fill=fillColor] (136.03,149.57) --
	(138.58,145.15) --
	(133.47,145.15) --
	cycle;

\path[fill=fillColor] (183.51,142.85) --
	(186.06,138.42) --
	(180.95,138.42) --
	cycle;
\definecolor{fillColor}{RGB}{97,156,255}

\path[fill=fillColor] ( 39.17,160.00) --
	( 42.96,160.00) --
	( 42.96,163.80) --
	( 39.17,163.80) --
	cycle;

\path[fill=fillColor] ( 86.65,160.51) --
	( 90.44,160.51) --
	( 90.44,164.31) --
	( 86.65,164.31) --
	cycle;

\path[fill=fillColor] (134.13,159.56) --
	(137.92,159.56) --
	(137.92,163.36) --
	(134.13,163.36) --
	cycle;

\path[fill=fillColor] (181.61,159.34) --
	(185.40,159.34) --
	(185.40,163.14) --
	(181.61,163.14) --
	cycle;
\end{scope}
\begin{scope}
\path[clip] (  0.00,  0.00) rectangle (195.13,173.45);
\definecolor{drawColor}{gray}{0.30}

\node[text=drawColor,anchor=base east,inner sep=0pt, outer sep=0pt, scale=  0.72] at ( 29.89, 56.50) {-0.75};

\node[text=drawColor,anchor=base east,inner sep=0pt, outer sep=0pt, scale=  0.72] at ( 29.89, 93.05) {-0.50};

\node[text=drawColor,anchor=base east,inner sep=0pt, outer sep=0pt, scale=  0.72] at ( 29.89,129.60) {-0.25};

\node[text=drawColor,anchor=base east,inner sep=0pt, outer sep=0pt, scale=  0.72] at ( 29.89,166.14) {0.00};
\end{scope}
\begin{scope}
\path[clip] (  0.00,  0.00) rectangle (195.13,173.45);
\definecolor{drawColor}{gray}{0.30}

\node[text=drawColor,anchor=base,inner sep=0pt, outer sep=0pt, scale=  0.72] at ( 41.07, 16.10) {1};

\node[text=drawColor,anchor=base,inner sep=0pt, outer sep=0pt, scale=  0.72] at ( 88.55, 16.10) {2};

\node[text=drawColor,anchor=base,inner sep=0pt, outer sep=0pt, scale=  0.72] at (136.03, 16.10) {4};

\node[text=drawColor,anchor=base,inner sep=0pt, outer sep=0pt, scale=  0.72] at (183.51, 16.10) {8};
\end{scope}
\begin{scope}
\path[clip] (  0.00,  0.00) rectangle (195.13,173.45);
\definecolor{drawColor}{RGB}{0,0,0}

\node[text=drawColor,anchor=base,inner sep=0pt, outer sep=0pt, scale=  0.90] at (112.29,  6.25) {Action space multiplier};
\end{scope}
\begin{scope}
\path[clip] (  0.00,  0.00) rectangle (195.13,173.45);
\definecolor{drawColor}{RGB}{0,0,0}

\node[text=drawColor,rotate= 90.00,anchor=base,inner sep=0pt, outer sep=0pt, scale=  0.90] at ( 10.70, 97.03) {Avg. Equity (\$/hand) vs. Best Response};
\end{scope}
\begin{scope}
\path[clip] (  0.00,  0.00) rectangle (195.13,173.45);
\definecolor{drawColor}{RGB}{248,118,109}

\path[draw=drawColor,line width= 0.5pt,line join=round] ( 39.89, 50.69) -- ( 51.45, 50.69);
\definecolor{fillColor}{RGB}{248,118,109}

\path[fill=fillColor] ( 45.67, 50.69) circle (  1.90);
\end{scope}
\begin{scope}
\path[clip] (  0.00,  0.00) rectangle (195.13,173.45);
\definecolor{drawColor}{RGB}{0,186,56}

\path[draw=drawColor,line width= 0.5pt,line join=round] ( 39.89, 42.25) -- ( 51.45, 42.25);
\definecolor{fillColor}{RGB}{0,186,56}

\path[fill=fillColor] ( 45.67, 45.20) --
	( 48.23, 40.78) --
	( 43.12, 40.78) --
	cycle;
\end{scope}
\begin{scope}
\path[clip] (  0.00,  0.00) rectangle (195.13,173.45);
\definecolor{drawColor}{RGB}{97,156,255}

\path[draw=drawColor,line width= 0.5pt,line join=round] ( 39.89, 33.82) -- ( 51.45, 33.82);
\definecolor{fillColor}{RGB}{97,156,255}

\path[fill=fillColor] ( 43.77, 31.92) --
	( 47.57, 31.92) --
	( 47.57, 35.72) --
	( 43.77, 35.72) --
	cycle;
\end{scope}
\begin{scope}
\path[clip] (  0.00,  0.00) rectangle (195.13,173.45);
\definecolor{drawColor}{RGB}{0,0,0}

\node[text=drawColor,anchor=base west,inner sep=0pt, outer sep=0pt, scale=  0.70] at ( 57.40, 48.27) {NeuRD};
\end{scope}
\begin{scope}
\path[clip] (  0.00,  0.00) rectangle (195.13,173.45);
\definecolor{drawColor}{RGB}{0,0,0}

\node[text=drawColor,anchor=base west,inner sep=0pt, outer sep=0pt, scale=  0.70] at ( 57.40, 39.84) {Softmax PG};
\end{scope}
\begin{scope}
\path[clip] (  0.00,  0.00) rectangle (195.13,173.45);
\definecolor{drawColor}{RGB}{0,0,0}

\node[text=drawColor,anchor=base west,inner sep=0pt, outer sep=0pt, scale=  0.70] at ( 57.40, 31.41) {Softmax PG + Entropy};
\end{scope}
\end{tikzpicture}}
\caption{{\bf Exploitability}: agents trained with NeuRD are increasingly exploitable as we scale the action space.}
\label{fig:neurd_vs_actions}
\end{subfigure}%
\hfill%
\begin{subfigure}[t]{0.5\textwidth}
\centering
\captionsetup{width=0.95\linewidth}
\input{snr-vs-exploitability.tex}
\caption{{\bf Update variance}: increases linearly for NeuRD as the action space scales and mass on dominated actions decreases.}
\label{fig:snr-vs-exploitability}
\end{subfigure}
\caption{Scaling the action space with dummy actions in the 3x3 2-player game; the dummy actions immediately lose the round, so the equilibria and state space are unchanged. (a) Vanilla R-NaD (NeuRD) exploitability degrades as the action space grows, while PG does not. The $y$-axis shows the agent's average equity per hand against an exact best response, computed following \citet{rudolph2026reevaluating} (Appendix~\ref{appx:exact_exploitability}); at $1\times$, the NeuRD agent is Solly-A. (b) Each point computes the relative variance $\mathbb{E}\|\hat\Delta - \mathbb{E}\hat\Delta\|^2 / \|\mathbb{E}\hat\Delta\|^2$ of the sampled per-state logit updates $\hat\Delta$ of NeuRD and Softmax PG (Appendix~\ref{appx:variance}) for a modified Solly-A, where we reallocate the probability mass on the $x$-axis from real actions uniformly onto the dummy actions -- thereby controlling how far away the policy is from (near-)equilibrium. NeuRD variance grows with the action space (action space size denoted by colors), and grows unboundedly as this mass shrinks towards zero (i.e.\ as the policy approaches equilibrium). The PG variance is bounded and nearly independent of the action space.}
\label{fig:action_scaling}
\end{figure}

Analyzing the variance of R-NaD's policy updates, i.e., NeuRD \citep{hennes2020neurd}, reveals the mechanism. Consider the tabular setting for simplicity, and let $y(s, a)$ denote the logits of $\pi(\cdot \mid s)$, and let $d^{\pi}(s)$ denote the probability of reaching $s$ under self-play with $\pi$. NeuRD's idealized update is $y(s, a) \gets y(s, a) + d^{\pi}(s) A^\pi(s, a)$. When estimating this update from a state-action pair $(s_i, a_i)$ sampled from self-play, we construct an unbiased estimator via an importance sampling correction: $y(s, a) \gets y(s, a) + A^\pi(s, a)\mathbf{1}[s_i = s, a_i = a] / \pi(a \mid s)$. 

A standard derivation (Appendix~\ref{appx:variance}) shows that the variance of this estimator at $(s, a)$, given $s_i = s$, is at least $\big(1 - \pi(a \mid s)\big) A^{\pi}(s, a)^2 / \pi(a \mid s)$. By a pigeonhole argument, the worst-case $1 / \pi(a \mid s)$ term grows at least linearly in $|\mathcal{A}|$, and it becomes unbounded as $\pi(a \mid s)$ shrinks towards zero -- which necessarily occurs for dominated actions as we approach equilibria.\footnote{In typical implementations, R-NaD controls this variance by stopping gradient flow through actions with (centered) logits outside a range $[-\beta, \beta]$ (the notation follows \citet{Stratego}), effectively imposing a floor and ceiling on the probability of taking each action. This floor reduces variance at the price of introducing bias in the update, and forcing substantial probability mass to be allocated to dominated actions; as a result tuning $\beta$ is insufficient to enable scaling.} Figure~\ref{fig:snr-vs-exploitability} illustrates this dependence: we modify the 3x3 2-player Solly-A agent from \cref{sec:method_3x3} to play the dummy game, by reallocating a certain amount of the action probability mass uniformly to dummy actions; we then measure the variance of the NeuRD update as we vary both this mass and $|\mathcal{A}|$. The observed variance scales as the theory predicts.

A natural fix simply drops the importance weight $1 / \pi(a \mid s)$, which yields an unbiased estimator of the classic softmax policy gradient update $y(s, a) \gets y(s, a) + d^\pi(s) \pi(a \mid s) A^\pi(s, a)$ instead. The resulting variance is independent of $|\mathcal{A}|$ and bounded as $\pi(a \mid s) \to 0$. The ``Softmax PG'' line in Figure~\ref{fig:snr-vs-exploitability} illustrates how this change impacts variance, and Figure~\ref{fig:neurd_vs_actions} shows the impact of this change on exploitability: while underperforming NeuRD in the base game, Softmax PG's exploitability is flat in the size of the action space.

The price of doing so is well-known: an action whose probability has collapsed receives vanishing updates, and recovers only very slowly, if at all, even if it becomes valuable in self-play later on in training \citep{hennes2020neurd, mei2020global}.   Following the strongly entropy-regularized PPO of \citet{rudolph2026reevaluating} and \citet{yu2025nashpg}, adding an entropy bonus adds sufficient exploration to ensure that high advantage actions do in fact accrue probability mass. Appendix~\ref{appx:a_vs_pi} demonstrates this on opening bids for the base 3x3 2-player game, for policies trained using each method. For Softmax PG with no bonus, several actions with significant positive advantage have probability mass below $10^{-4}$. In contrast, with the entropy bonus no action retains a significantly positive advantage: every profitable action accrues enough mass that its advantage is driven to zero or below. Figure~\ref{fig:neurd_vs_actions} shows that this ultimately results in a much less exploitable policy. In the base 3x3 2-player game, the Solly-B recipe (Softmax PG with the entropy bonus) reaches an exact exploitability of \$0.046 per hand, compared with \$0.169 for Solly-A's vanilla R-NaD.

Together, these levers give the recipe for Solly-B: R-NaD with NeuRD updates replaced by Softmax PG, and adding an entropy bonus. The full procedure is given in Algorithm~\ref{alg:rnad_pg} (Appendix~\ref{appx:sollyb}). We also ablate these levers on the 8x10 3-player game, finding qualitatively similar results: vanilla R-NaD loses \$0.50 per hand to its BR (the BR wins every hand via challenge); Softmax PG with no entropy bonus loses \$0.418; and adding the entropy bonus loses only \$0.053. Table~\ref{tab:results_summary} reports Solly-B's performance vs.\ its BR and vs.\ elite humans in both 8x10 3-player and 8x10 5-player configurations. Against its BR, Solly-B loses only \$0.033 per hand per seat in the 3-player game and \$0.006 in the 5-player game. Against elite humans, a single Solly-B seat wins \$0.31 $\pm$ \$0.15 per hand against two humans in the 3-player game, and is statistically indistinguishable from four humans in the 5-player game ($+$\$0.01 $\pm$ \$0.21); we discuss these results in Section~\ref{sec:evaluation}.

We note that this algorithm can be viewed as a special case of the RNaD-PPO variant studied in \citet{yu2025nashpg}, as softmax PG is equivalent to PPO \citep{schulman2017ppo} with a single gradient step per batch of trajectories, and is It is also similar to the deep variant of MMD \citep{sokota2023unified}. However, \citet{yu2025nashpg} attribute the performance gains from replacing NeuRD with PPO to ``a substantially more mature set of algorithmic stabilizations,'' and \citet{sokota2023unified} do not identify variance as the mechanism. In contrast, we demonstrate that the minimal mechanism for improving over R-NaD is variance reduction, without further algorithmic stabilizations; and we demonstrate that this approach can achieve elite-level play in games with three or more players.\par\vspace{0pt plus 1fill}

\section{Elite Human Evaluation}
\label{sec:evaluation}

\begin{table}[t]
	\centering
	{\small
	\setlength{\tabcolsep}{4pt}
	\begin{tabular}{lcl rrrr}
		\toprule
		& \multicolumn{2}{c}{\textbf{Game Setting}} & & & & \\
		\cmidrule(lr){2-3}
		\textbf{Configuration} & \textbf{Solly seats} & \textbf{Opponents} & \textbf{Hands} & \textbf{Solly Win \%} & \textbf{Equity / hand} & \textbf{NI $p$} \\
		\midrule
		\multicolumn{7}{l}{\textit{Solly-A (reduced-format)}} \\
		\midrule
		$3{\times}3$, 2-player & 1 & 1 Elite Human  & 100    & 48\% & $-$\$0.04 $\pm$ \$0.10 & 0.117 \\
		                       & 1 & Exact Best Response & -- & -- & $-$\$0.169 & -- \\
		\addlinespace
		$5{\times}5$, 2-player & 1 & 1 Elite Human  & 100    & 55\% & \$0.10 $\pm$ \$0.10 & \textbf{0.005} \\
		                       & 1 & Best Response  & 50,000 & 42\% & $-$\$0.162 $\pm$ \$0.003 & -- \\
		\addlinespace
		$3{\times}3$, 3-player & 1 & 2 Elite Humans & 100    & 54\% & \$0.17 $\pm$ \$0.15 & \textbf{0.015} \\
		                       & 2 & Best Response  & 50,000 & 41\% & $-$\$0.125 $\pm$ \$0.003 & -- \\
		\midrule
		\multicolumn{7}{l}{\textit{Solly-B (full game)}} \\
		\midrule
		$8{\times}10$, 3-player & 1 & 2 Elite Humans & 100    & 55\%  & \$0.31 $\pm$ \$0.15 & \textbf{0.001} \\
		                        & 2 & 1 Elite Human  & 100    & 49\%  & -\$0.03 $\pm$ \$0.07 & \textbf{0.033} \\
		                        & 2 & Best Response  & 50,000 & 51\% & $-$\$0.033 $\pm$ \$0.003 & -- \\
		\addlinespace
		$8{\times}10$, 5-player & 1 & 4 Elite Humans & 100    & 46\%  & \$0.01 $\pm$ \$0.21 & 0.210 \\
		                        & 4 & 1 Elite Human  & 100    & 45\%  & \$0.01 $\pm$ \$0.06 & \textbf{0.003} \\
		                        & 4 & Best Response  & 50,000 & 55\% & $-$\$0.006 $\pm$ \$0.003 & -- \\
		\bottomrule
	\end{tabular}
	}
    \vspace{3mm}
	\caption{Solly's performance against humans and best response agents, showing the average equity (stakes) Solly won per hand per seat, $\pm$ one standard error. \emph{Solly seats} is the number of seats played by copies of Solly; the remaining seats are filled by the listed opponents. For $>2$ player games, ``Win \%'' includes both wins by bid and wins by challenge, which have asymmetric rewards; equity simply sums these rewards. This discrepancy means that Solly-B is able to win $>50\%$ of games against its BR, while losing equity on average. \emph{Exact Best Response} is the exact exploitability, computed over the full game tree following \citet{rudolph2026reevaluating} (Appendix~\ref{appx:exact_exploitability}); it is available only for $3{\times}3$ 2-player. All other best responses are learned and give lower bounds on exploitability. \emph{NI $p$} is the $p$-value of a one-sided non-inferiority $t$-test against $H_0$: Solly's equity per hand $\leq -\$0.16$ (bold: $p < 0.05$); it applies only to games against humans. In cases where Solly occupies multiple seats, (a) equity is reported as ``per seat'' i.e. the average equity of all copies, and (b) win rate is the average over Solly seats.}
    \label{tab:results_summary}
\end{table}

Our primary evaluation is game-play against elite human players, which has not previously been attempted for algorithms in this class. Solly's opponents played Liar's Poker on Wall Street during the 1980s and 1990s, had extensive experience playing for high stakes, have thought deeply about the game and its bidding dynamics and in some cases developed theory for optimal play. We include their names and backgrounds in Appendix \ref{appx:players}. 

The primary metric we evaluate is equity per hand, i.e., average dollars won per hand by a single Solly agent. For completeness we also report win rate, i.e., the proportion of hands in which Solly received a positive reward, either through a successful bid or through a successful challenge. Note that this metric can be misleading in 3+ player settings, where payoffs are asymmetric -- players can win the majority of small hands (in Liar's Poker this would be via challenges), but lose larger hands (wrong bids) and end up with less money. In settings where multiple Solly copies play at the same table, metrics are computed for each copy, then averaged across all copies. Table \ref{tab:results_summary} summarizes our results for both Solly-A and Solly-B, across various agents and game configurations. As a robustness check, we also compute an Elo-like rating (following \citet{bakhtin2023diplodocus}) that adjusts for table composition; Table~\ref{tab:elo_main} reports per-player results by average equity and Elo. 

In evaluations against elite human players, measuring a statistically significant improvement is generally considered difficult, since adding rounds is costly, and even a strong agent's advantage over elite players is likely to be small. For our 8x10 5-player games, for example, we would need to play about 6,800 rounds against human players to shrink the width of our 95\% CI on equity per hand to \$0.10, based on the variance measured in our evaluations. The literature reflects the same problem: either no statistical inference is provided \citep{diplomacy2022, Stratego}, results are statistically insignificant \citep{cmu2015claudico, bakhtin2023diplodocus} or incorrectly assume independence of trials \citep{sokota2026scalable}, or significance is achieved only with a massive number of trials (120,000 hands for heads-up poker \citep{brown2018libratus}; 10,000 hands with AIVAT for six-player poker \citep{brown2019pluribus, burch2018aivat}).

Following this literature, we claim performance comparable to elite humans rather than superiority, and we report two types of results: first, Solly's equity per hand in each setting, with standard errors, which give our best bounds on Solly's performance but are largely under-powered to exclude zero; second, non-inferiority tests, i.e., one-sided t-tests against the null hypothesis that Solly's equity per hand is less than $-$\$0.16, which are sufficiently powered for us to identify (in most settings) that Solly does not substantially under-perform human players. We polled our elite players to estimate the expected equity per hand an average human player could expect to lose playing at a table of elite players. We averaged their responses to choose the non-inferiority threshold; the \$0.16 threshold emerged for 8x10 in both 3-player and 5-player.

\subsection{Results}
\label{sec:Results}

For testing the performance of Solly-A, we selected a group of six players and played games in different configurations, both online and in-person. We first tested our agent heads-up against humans and found that the agent was comparable to the best Liar's Poker players. In particular, Solly-A played at an expert level in the 3-player setting. Across 100 rounds featuring two humans against the AI agent, Solly won equity in 54\% of hands, with an average per-hand equity of \$0.17 (standard error of \$0.15). The corresponding confidence interval does not exclude zero, but it is enough to establish non-inferiority at the $-$\$0.16 margin ($p = 0.015$).

We test Solly-B on the canonical 8x10 game in four configurations of 100 hands each (400 hands in total): two game sizes (3-player and 5-player) and two table compositions (one Solly against a table of humans, and one human against a table of Sollys). The opponents include five of the players who faced Solly-A and four new players, all former elite players at Salomon Brothers.

In each configuration, Solly performs at a level comparable to the best humans (Table~\ref{tab:results_summary}). Solly-B is non-inferior at the $-$\$0.16 margin in 3-player against two humans ($p = 0.001$), 3-player with two Solly seats against one human ($p = 0.033$), and in 5-player with four Solly seats against one human ($p = 0.003$). The exception is 5-player with a single Solly against four humans, the noisiest configuration: Solly's equity of $+$\$0.01 per hand has a standard error of \$0.21, so we cannot rule out that Solly is more than \$0.16 per hand worse than the humans ($p = 0.210$). The one result that differs significantly from zero is 3-player against two humans, where a single Solly-B seat won \$0.31 per hand (two-sided $p = 0.045$). 

To place Solly's performance in context with human players, we report individual player rankings in Table~\ref{tab:elo_main}. By raw equity, Solly ranked first of six in 3-player, and fifth of seven in 5-player Liar's Poker. To quantify uncertainty: over 1,000 bootstrap samples, Solly places in the top three players in 92\% of samples for 3P, and 44\% of samples for 5P. Following \citet{bakhtin2023diplodocus}, we also fit BayesElo ratings \citep{coulom2008bayeselo}, which adjusts earnings for table composition (Table~\ref{tab:elo_main}; Appendix~\ref{appx:elo}). We report each rating in units of expected equity per hand against an average table. Results are largely similar: Solly ranks second of six in 3-player, and fifth of seven in 5-player; and places top three in 93\% of samples for 3P and 35\% of samples for 5P.

\begin{table}[h!]
    \centering
    {\footnotesize
    \setlength{\tabcolsep}{3pt}
    \begin{tabular}[t]{l r r r}
        \multicolumn{4}{c}{\textit{$8{\times}10$, 3-player (2 humans vs.\ 1 Solly)}} \\
        \toprule
        \textbf{Player} & \textbf{Hands} & \textbf{Equity, \$/hand} & \textbf{Elo, \$/hand} \\
        \midrule
        \textbf{Solly-B-3p} & 100 & $+0.31 \pm 0.15$ & $+0.26 \pm 0.14$ \\
        Player A & 15 & $+0.27 \pm 0.37$ & $+0.36 \pm 0.30$ \\  
        Player D & 35 & $+0.09 \pm 0.23$ & $-0.04 \pm 0.21$ \\  
        Player B & 50 & $0.00 \pm 0.19$ & $+0.11 \pm 0.21$ \\  
        Player C & 65 & $-0.22 \pm 0.17$ & $-0.02 \pm 0.17$ \\  
        Player E & 35 & $-0.69 \pm 0.18$ & $-0.59 \pm 0.18$ \\  
        \bottomrule
    \end{tabular}
    \hfill
    \begin{tabular}[t]{l r r r}
        \multicolumn{4}{c}{\textit{$8{\times}10$, 5-player (4 humans vs.\ 1 Solly)}} \\
        \toprule
        \textbf{Player} & \textbf{Hands} & \textbf{Equity, \$/hand} & \textbf{Elo, \$/hand} \\
        \midrule
        Player D & 35 & $+0.46 \pm 0.40$ & $+0.38 \pm 0.32$ \\  
        Player C & 100 & $+0.11 \pm 0.17$ & $+0.13 \pm 0.16$ \\  
        Player B & 65 & $+0.08 \pm 0.21$ & $+0.08 \pm 0.20$ \\  
        Player E & 100 & $+0.01 \pm 0.21$ & $0.00 \pm 0.19$ \\  
        \textbf{Solly-B-5p} & 100 & $+0.01 \pm 0.21$ & $-0.02 \pm 0.17$ \\
        Player A & 65 & $-0.31 \pm 0.28$ & $-0.30 \pm 0.23$ \\  
        Player F & 35 & $-0.40 \pm 0.30$ & $-0.25 \pm 0.26$ \\  
        \bottomrule
    \end{tabular}
    }
    \vspace{3mm}
    \caption{Raw equity per hand and BayesElo ratings \citep{coulom2008bayeselo} for the in-person $8{\times}10$ sessions, fit as in \citet{bakhtin2023diplodocus}. Players are orderd by equity per hand. ``Elo, \$/hand'' is the rating converted to expected equity per hand at an average seat against an average table. $\pm$ are one SE (bootstrap for ratings). Full results are in Appendix~\ref{appx:elo}.}
    \label{tab:elo_main}
\end{table}

A common concern is how players are incentivized. The elite human players are an abnormally competitive and successful cohort. Nevertheless, we staked Solly to play for money in some trials and allowed human players to make monetary side bets among themselves. We saw no discernible difference between incentivized and non-incentivized games.

Appendix~\ref{appx:hand_quality} breaks down Solly's performance along several dimensions. Broken down by hand quality, Solly's wins most often with the best hands, as expected of a strong player Solly's advantage over humans was sometimes largest on average-quality hands, which we hypothesize reflects poor calibration by humans when the outcome is uncertain. We also inspected the agent's action probabilities across a range of situations and found them to be logically consistent and well randomized. Finally, Solly's outcome percentages when challenging and when bidding are strikingly similar to those of the elite humans (Table~\ref{tab:outcome_type}).

Overall, Solly's results hold across player counts, AI-human table mixtures, and incentivized and non-incentivized games and across win rate, equity, and BayesElo ratings. There was anecdotal evidence that Solly may be superior to elite humans, but establishing this with statistical confidence would require more hands.

\subsection{Analysis of play}

The elite human players often prepared in advance of the games by calculating hand distributions, kept track of bidding histories in real time, and were generally very competitive. The humans shared their attempts to adapt to Solly, whereas Solly did not use test-time compute to adapt to the humans. The human players noted that Solly gave away no information via speed of bid or body language; conversely it could not use information that humans might have leaked. The human players commented that Solly randomized its play more than humans who often exhibit biases.

Solly learned advanced strategies such as passively challenging with a good hand (several of a single digit) and then bidding the number aggressively in a later round. Likewise, it sometimes bid a digit multiple times when it held none of that digit, only to challenge a higher bid of that digit by an opponent or rebid to a different digit. Solly also used the rebid feature to bluff more than humans, often with success, suggesting that elite human equilibrium play was previously suboptimal. This is surprising, as bluffing in imperfect games is thought by some experts to be a skill that favors humans. See Appendix \ref{appx:hand_quality} for a complete breakdown of the performance data. 

Like other AI systems developed for playing games, Solly appears to have also learned novel strategies. It rarely made use of an opening `forcing bid,' long thought to be an important strategy by human players. There were also several instances in which Solly made extremely counterintuitive bids that confused the human players and ended with Solly winning the hand. 

\section{Discussion}
\label{sec:discussion}

In this paper, we presented Solly, the first AI to play expert-level Liar’s Poker, a game particularly suitable for developing RL agents in an imperfect information, permanently multi-player setting. Our evaluations show that Solly is difficult to exploit via a learned best response; outperforms elite players at 8x10 3-player Liar's Poker; and plays comparably to elite players in the canonical 8x10 5-player setting (although these evaluations are limited by noise). Solly played advanced bidding and confounded human attempts to systematically exploit it with highly randomized and contextually aware playing. 

In developing Solly, we provide evidence that simple self-play policy gradient algorithms generalize to multi-player games, and identify minimal algorithmic modifications required to overcome variance issues inherent to R-NaD with sampled trajectories, thereby allowing it to scale to large games. This provides grounding for recent work \cite{yu2025nashpg,sokota2023unified} proposing similar approaches in 2-player settings, and extends the evidence for their efficacy to $3+$-player games. The properties of Liar's Poker itself -- persistent multi-player interaction, configurability to different game sizes, and the availability of elite human players -- were all instrumental to understanding the behavior of these algorithms, and we hope that Liar's Poker will serve as a testbed for algorithmic research in games going forward. 

Evaluation of game-playing agents remains challenging, and while high-quality evaluation is one of the main contributions of this paper, we acknowledge several limitations. In particular, due to the number of hands we were able to play, substantial uncertainty remains regarding Solly's performance relative to humans in the full 8x10 5-player game.  Our exploitability analysis also only bounds exploitability constructively, and is unable to provide true worst-case guarantees beyond the smallest settings. Constructing experimental designs or performance certificates to provide high quality evaluation within these bounds remains an important direction for future work.

Further, Solly's performance in a laboratory setting may not fully reflect its performance in the wild. Solly's human opponents could plausibly have performed better with more time to study Solly, or would have adapted to Solly's play over time. Our humans noted that real games were predicated on money and social status. Although we did allow monetary bets in the full game, it is possible higher stakes and a public leaderboard would have further incentivized our elite humans to play better.\footnote{Some participants posited the opposite: perhaps the lack of social status actual removed external pressures, e.g. hesitation to let the group down in the last position with a losing challenge.} We did not exhaustively test all configurations of the game, so it is possible that performance would have degraded with a very large group or a specific mixture of AI and human players.

In conclusion, this work shows that policy gradient methods with no test-time compute can be highly effective in building agents that operate in settings with imperfect information and economic incentives and compete with sophisticated humans and other similarly trained agents.

\begin{ack}
The authors acknowledge the computational resources and support provided by the Briger Family Digital Finance Lab at the Columbia Business School.

We acknowledge significant contributions by Jefferey Rosenbluth and William Wong in the early stages of this
research. We also benefited from helpful discussions with Victor Haghani, Marc Lanctot, Bart de Vylder, Zachary
Lipton, Noam Brown, David Buch, Adrian Weller, and Utkarsh Patange. Anonymous reviewers provided very helpful feedback. We extend gratitude to the human players who spent hours playing Solly.
\end{ack}

\bibliographystyle{plainnat}
\bibliography{references}

@article{Stratego,
  title={Mastering the game of Stratego with model-free multiagent reinforcement learning},
  author={Julien Perolat and others},
  journal={Science},
  volume={378},
  number={6623},
  pages={990--996},
  year={2022},
  doi={10.1126/science.add4679}
}

@InProceedings{rnad-perolat21a,
  title = 	 {From Poincar{é} Recurrence to Convergence in Imperfect Information Games: Finding Equilibrium via Regularization},
  author =       {Perolat, Julien and others},
  booktitle = {Proceedings of the 38th International Conference on Machine Learning},
  pages = 	 {8525--8535},
  year = 	 {2021},
  editor = 	 {Meila, Marina and Zhang, Tong},
  volume = 	 {139},
  series = 	 {Proceedings of Machine Learning Research},
  month = 	 {July},
  publisher =    {PMLR}
}

@Article{shi2022,
AUTHOR = {Shi, Daming and Guo, Xudong and Liu, Yi and Fan, Wenhui},
TITLE = {Optimal Policy of Multiplayer Poker via Actor-Critic Reinforcement Learning},
JOURNAL = {Entropy},
VOLUME = {24},
YEAR = {2022},
NUMBER = {6},
ARTICLE-NUMBER = {774},
URL = {https://www.mdpi.com/1099-4300/24/6/774},
PubMedID = {35741495},
ISSN = {1099-4300},
DOI = {10.3390/e24060774}
}

@article{
brown2018libratus,
author = {Noam Brown  and Tuomas Sandholm },
title = {Superhuman AI for heads-up no-limit poker: Libratus beats top professionals},
journal = {Science},
volume = {359},
number = {6374},
pages = {418-424},
year = {2018},
doi = {10.1126/science.aao1733},
URL = {https://www.science.org/doi/abs/10.1126/science.aao1733},
eprint = {https://www.science.org/doi/pdf/10.1126/science.aao1733}}

@article{
brown2019pluribus,
author = {Noam Brown  and Tuomas Sandholm },
title = {Superhuman AI for multiplayer poker},
journal = {Science},
volume = {365},
number = {6456},
pages = {885-890},
year = {2019},
doi = {10.1126/science.aay2400},
URL = {https://www.science.org/doi/abs/10.1126/science.aay2400},
eprint = {https://www.science.org/doi/pdf/10.1126/science.aay2400}}

@article{
diplomacy2022,
author = {Meta Fundamental AI Research Diplomacy Team FAIR and Anton Bakhtin  and Noam Brown  and Emily Dinan  and Gabriele Farina  and Colin Flaherty  and Daniel Fried  and Andrew Goff  and Jonathan Gray  and Hengyuan Hu  and Athul Paul Jacob  and Mojtaba Komeili  and Karthik Konath  and Minae Kwon  and Adam Lerer  and Mike Lewis  and Alexander H. Miller  and Sasha Mitts  and Adithya Renduchintala  and Stephen Roller  and Dirk Rowe  and Weiyan Shi  and Joe Spisak  and Alexander Wei  and David Wu  and Hugh Zhang  and Markus Zijlstra },
title = {Human-level play in the game of {Diplomacy} by combining language models with strategic reasoning},
journal = {Science},
volume = {378},
number = {6624},
pages = {1067-1074},
year = {2022},
doi = {10.1126/science.ade9097},
URL = {https://www.science.org/doi/abs/10.1126/science.ade9097},
eprint = {https://www.science.org/doi/pdf/10.1126/science.ade9097}}

@inproceedings{gendre2019dudo,
  title     = {Counterfactual Regret Minimisation for Playing the Multiplayer Bluffing Dice Game Dudo},
  author    = {Quentin Gendre and Tomoyuki Kaneko},
  booktitle = {The 24th Game Programming Workshop},
  year      = {2019},
  publisher = {Information Processing Society of Japan},
  pages     = {181--187},
  url       = {https://ipsj.ixsq.nii.ac.jp/records/199993}
}

@article{campbell2002deep,
  title   = {Deep Blue},
  author  = {Murray Campbell and A. Joseph Hoane Jr. and Feng-hsiung Hsu},
  journal = {Artificial Intelligence},
  volume  = {134},
  number  = {1--2},
  pages   = {57--83},
  year    = {2002},
  publisher = {Elsevier},
  doi     = {10.1016/S0004-3702(01)00129-1}
}

@article{silver2016mastering,
  title   = {Mastering the game of Go with deep neural networks and tree search},
  author  = {Silver, David and others},
  journal = {Nature},
  volume  = {529},
  number  = {7587},
  pages   = {484--489},
  year    = {2016},
  publisher = {Nature Publishing Group},
  doi     = {10.1038/nature16961}
}

@article{tversky1974judgment,
  title={Judgment under Uncertainty: Heuristics and Biases},
  author={Tversky, Amos and Kahneman, Daniel},
  journal={Science},
  volume={185},
  number={4157},
  pages={1124--1131},
  year={1974},
  publisher={American Association for the Advancement of Science}
}

@book{ShohamLeytonBrown09,
  title     = {Multiagent Systems: Algorithmic, Game-Theoretic, and Logical Foundations},
  author    = {Shoham, Yoav and Leyton-Brown, Kevin},
  year      = {2009},
  publisher = {Cambridge University Press},
  address   = {Cambridge, UK},
  isbn      = {978-0521899437}
}

@book{lewis1989liars,
  title     = {Liar's Poker: Rising Through the Wreckage on Wall Street},
  author    = {Lewis, Michael},
  year      = {1989},
  publisher = {W. W. Norton \& Company},
  address   = {New York},
  isbn      = {978-0393027501}
}

@article{lanctot2019openspiel,
  title     = {OpenSpiel: A Framework for Reinforcement Learning in Games},
  author    = {Lanctot, Marc and others},
  journal   = {arXiv preprint arXiv:1908.09453},
  year      = {2019},
  url       = {https://arxiv.org/abs/1908.09453}
}

@inproceedings{sokota2023unified,
  title={A Unified Approach to Reinforcement Learning, Quantal Response Equilibria, and Two-Player Zero-Sum Games},
  author={Samuel Sokota and others},
  booktitle={International Conference on Learning Representations (ICLR)},
  year={2023},
  url={https://arxiv.org/abs/2206.05825}
}

@inproceedings{etessami2007complexity,
  author    = {Kousha Etessami and Mihalis Yannakakis},
  title     = {On the Complexity of Nash Equilibria and Other Fixed Points},
  booktitle = {Proceedings of the 48th Annual IEEE Symposium on Foundations of Computer Science (FOCS 2007)},
  year      = {2007},
  pages     = {113--123},
  publisher = {IEEE},
  doi       = {10.1109/FOCS.2007.39}
}

@article{daskalakis2009computing,
  author    = {Constantinos Daskalakis and Paul W. Goldberg and Christos H. Papadimitriou},
  title     = {The Complexity of Computing a {Nash} Equilibrium},
  journal   = {Communications of the ACM},
  volume    = {52},
  number    = {2},
  pages     = {89--97},
  year      = {2009},
  publisher = {Association for Computing Machinery},
  doi       = {10.1145/1461928.1461951}
}

@article{sokota2026scalable,
  author    = {Sokota, Samuel and Vinitsky, Eugene and Hu, Hengyuan and Fan, Zhiyuan and Kolter, J. Zico and Farina, Gabriele},
  title     = {Scalable decision-making for games of imperfect information},
  journal   = {Nature},
  year      = {2026},
  volume    = {658},
  number    = {8134},
  pages     = {55--59},
  doi       = {10.1038/s41586-026-11036-y},
  url       = {https://doi.org/10.1038/s41586-026-11036-y}
}

@InProceedings{balduzzi18a,
  title = 	 {The Mechanics of n-Player Differentiable Games},
  author =       {Balduzzi, David and Racaniere, Sebastien and Martens, James and Foerster, Jakob and Tuyls, Karl and Graepel, Thore},
  booktitle = 	 {Proceedings of the 35th International Conference on Machine Learning},
  pages = 	 {354--363},
  year = 	 {2018},
  editor = 	 {Dy, Jennifer and Krause, Andreas},
  volume = 	 {80},
  series = 	 {Proceedings of Machine Learning Research},
  month = 	 {10--15 Jul},
  publisher =    {PMLR},
  url = 	 {https://proceedings.mlr.press/v80/balduzzi18a.html}
}

@InProceedings{gidel19a,
  title = 	 {Negative Momentum for Improved Game Dynamics},
  author =       {Gidel, Gauthier and Hemmat, Reyhane Askari and Pezeshki, Mohammad and Priol, R\'emi Le and Huang, Gabriel and Lacoste-Julien, Simon and Mitliagkas, Ioannis},
  booktitle = 	 {Proceedings of the Twenty-Second International Conference on Artificial Intelligence and Statistics},
  pages = 	 {1802--1811},
  year = 	 {2019},
  editor = 	 {Chaudhuri, Kamalika and Sugiyama, Masashi},
  volume = 	 {89},
  series = 	 {Proceedings of Machine Learning Research},
  month = 	 {16--18 Apr},
  publisher =    {PMLR},
  url = 	 {https://proceedings.mlr.press/v89/gidel19a.html}
}

@InProceedings{neller2012,
author="Neller, Todd W.
and Hnath, Steven",
editor="van den Herik, H. Jaap
and Plaat, Aske",
title="Approximating Optimal Dudo Play with Fixed-Strategy Iteration Counterfactual Regret Minimization",
booktitle="Advances in Computer Games",
year="2012",
publisher="Springer Berlin Heidelberg",
address="Berlin, Heidelberg",
pages="170--183",
isbn="978-3-642-31866-5"
}

@article{bowling2017,
author = {Bowling, Michael and Burch, Neil and Johanson, Michael and Tammelin, Oskari},
title = {Heads-up limit hold'em poker is solved},
year = {2017},
issue_date = {November 2017},
publisher = {Association for Computing Machinery},
address = {New York, NY, USA},
volume = {60},
number = {11},
issn = {0001-0782},
url = {https://doi.org/10.1145/3131284},
doi = {10.1145/3131284},
journal = {Commun. ACM},
month = nov,
pages = {81–88},
numpages = {8}
}

@misc{dewey2026beyond,
      title={Beyond Reasoning: RL-Policy Guided LLM Inference for Efficient Strategy in Liar’s Poker}, 
      author={Richard Dewey and Janos Botyanszki and Ciamac C. Moallemi and Andrew T. Zheng},
      year={2026},
      eprint={2511.03724},
      archivePrefix={arXiv},
      primaryClass={cs.AI},
      url={https://arxiv.org/abs/2511.03724}, 
}

@article{schulman2017ppo,
  title={Proximal Policy Optimization Algorithms},
  author={Schulman, John and Wolski, Filip and Dhariwal, Prafulla and Radford, Alec and Klimov, Oleg},
  journal={arXiv preprint arXiv:1707.06347},
  year={2017}
}

@inproceedings{rudolph2026reevaluating,
  title={Reevaluating Policy Gradient Methods for Imperfect-Information Games},
  author={Rudolph, Max and Lichtl{\'e}, Nathan and Mohammadpour, Sobhan and Bayen, Alexandre and Kolter, J. Zico and Zhang, Amy and Farina, Gabriele and Vinitsky, Eugene and Sokota, Samuel},
  booktitle={International Conference on Learning Representations (ICLR)},
  year={2026},
  url={https://arxiv.org/abs/2502.08938}
}

@article{yu2025nashpg,
  title={{NashPG}: A Policy Gradient Method with Iteratively Refined Regularization for Finding {Nash} Equilibria},
  author={Yu, Eason and Liu, Tzu Hao and Canonne, Cl{\'e}ment L. and Wang, Yunke and Xu, Chang and Tran, Nguyen H. and Albrecht, Stefano V.},
  journal={Transactions on Machine Learning Research},
  year={2026},
  note={arXiv:2510.18183},
  url={https://arxiv.org/abs/2510.18183}
}

@inproceedings{hennes2020neurd,
  title={Neural Replicator Dynamics: Multiagent Learning via Hedging Policy Gradients},
  author={Hennes, Daniel and Morrill, Dustin and Omidshafiei, Shayegan and Munos, R{\'e}mi and Perolat, Julien and Lanctot, Marc and Gruslys, Audrunas and Lespiau, Jean-Baptiste and Parmas, Paavo and Du{\'e}{\~n}ez-Guzm{\'a}n, Edgar and Tuyls, Karl},
  booktitle={Proceedings of the 19th International Conference on Autonomous Agents and MultiAgent Systems (AAMAS)},
  pages={492--501},
  year={2020}
}

@misc{morrillInterpolatingSoftmaxPolicy2022,
  title = {Interpolating {{Between Softmax Policy Gradient}} and {{Neural Replicator Dynamics}} with {{Capped Implicit Exploration}}},
  author = {Morrill, Dustin and Saleh, Esra'a and Bowling, Michael and Greenwald, Amy},
  year = 2022,
  month = jun,
  number = {arXiv:2206.02036},
  eprint = {2206.02036},
  primaryclass = {cs.LG},
  publisher = {arXiv},
  doi = {10.48550/arXiv.2206.02036},
  urldate = {2026-10-26},
  archiveprefix = {arXiv}
}

@inproceedings{mei2020global,
  title={On the Global Convergence Rates of Softmax Policy Gradient Methods},
  author={Mei, Jincheng and Xiao, Chenjun and Szepesv{\'a}ri, Csaba and Schuurmans, Dale},
  booktitle={Proceedings of the 37th International Conference on Machine Learning},
  series={Proceedings of Machine Learning Research},
  volume={119},
  pages={6820--6829},
  publisher={PMLR},
  year={2020}
}

@misc{berner2019dota,
  title={Dota 2 with Large Scale Deep Reinforcement Learning},
  author={Berner, Christopher and others},
  year={2019},
  howpublished={arXiv preprint arXiv:1912.06680},
  url={https://arxiv.org/abs/1912.06680}
}

@misc{li2020suphx,
  title={Suphx: Mastering Mahjong with Deep Reinforcement Learning},
  author={Li, Junjie and Koyamada, Sotetsu and Ye, Qiwei and Liu, Guoqing and Wang, Chao and Yang, Ruihan and Zhao, Li and Qin, Tao and Liu, Tie-Yan and Hon, Hsiao-Wuen},
  year={2020},
  howpublished={arXiv preprint arXiv:2003.13590},
  url={https://arxiv.org/abs/2003.13590}
}

@inproceedings{zhao2022mahjong,
author = {Zhao, Xiangyu and Holden, Sean B.},
title = {Towards a Competitive 3-Player Mahjong AI using Deep Reinforcement Learning},
year = {2022},
publisher = {IEEE Press},
url = {https://doi.org/10.1109/CoG51982.2022.9893576},
doi = {10.1109/CoG51982.2022.9893576},
booktitle = {2022 IEEE Conference on Games (CoG)},
pages = {524–527},
numpages = {4}
}

@misc{charlesworth2018,
  author       = {Henry Charlesworth},
  title        = {Application of Self-Play Reinforcement Learning to a Four-Player Game
                  of Imperfect Information},
  year         = {2018},
  url          = {https://doi.org/10.48550/arXiv.1808.10442},
  howpublished={arXiv preprint arXiv:1808.10442},
  doi          = {10.48550/ARXIV.1808.10442}
}

@inproceedings{ouyang2022rlhf,
  title     = {Training language models to follow instructions with human feedback},
  author    = {Ouyang, Long and Wu, Jeff and Jiang, Xu and Almeida, Diogo and Wainwright, Carroll and Mishkin, Pamela and Zhang, Chong and Agarwal, Sandhini and Slama, Katarina and Ray, Alex and Schulman, John and Hilton, Jacob and Kelton, Fraser and Miller, Luke and Simens, Maddie and Askell, Amanda and Welinder, Peter and Christiano, Paul and Leike, Jan and Lowe, Ryan},
  booktitle = {Advances in Neural Information Processing Systems},
  volume    = {35},
  year      = {2022}
}

@article{deepseek2025r1,
  title   = {{DeepSeek-R1} incentivizes reasoning in {LLMs} through reinforcement learning},
  author  = {{DeepSeek-AI} and Guo, Daya and Yang, Dejian and Zhang, Haowei and Song, Junxiao and Zhang, Ruoyu and Xu, Runxin and Zhu, Qihao and Ma, Shirong and Wang, Peiyi and Bi, Xiao and others},
  journal = {Nature},
  volume  = {645},
  pages   = {633--638},
  year    = {2025}
}

@inproceedings{spiral2025,
  title     = {{SPIRAL}: Self-play on zero-sum games incentivizes reasoning via multi-agent multi-turn reinforcement learning},
  author    = {Liu, Bo and Guertler, Leon and Yu, Simon and Liu, Zichen and Qi, Penghui and Balcells, Daniel and Liu, Mickel and Tan, Cheston and Shi, Weiyan and Lin, Min and Lee, Wee Sun and Jaques, Natasha},
  booktitle = {International Conference on Learning Representations},
  year      = {2026},
  note      = {arXiv:2506.24119}
}

@inproceedings{abdelnabi2024negotiation,
  title     = {Cooperation, competition, and maliciousness: {LLM}-stakeholders interactive negotiation},
  author    = {Abdelnabi, Sahar and Gomaa, Amr and Sivaprasad, Sarath and Sch{\"o}nherr, Lea and Fritz, Mario},
  booktitle = {Advances in Neural Information Processing Systems (Datasets and Benchmarks Track)},
  year      = {2024},
  note      = {arXiv:2309.17234}
}

@article{chen2024aucarena,
  title   = {Put your money where your mouth is: Evaluating strategic planning and execution of {LLM} agents in an auction arena},
  author  = {Chen, Jiangjie and Yuan, Siyu and Ye, Rong and Majumder, Bodhisattwa Prasad and Richardson, Kyle},
  journal = {arXiv preprint arXiv:2310.05746},
  year    = {2024}
}

@article{fish2024collusion,
  title   = {Algorithmic collusion by large language models},
  author  = {Fish, Sara and Gonczarowski, Yannai A. and Shorrer, Ran I.},
  journal = {arXiv preprint arXiv:2404.00806},
  year    = {2024}
}

@article{bradley1952rank,
  title={Rank analysis of incomplete block designs: I. The method of paired comparisons},
  author={Bradley, Ralph Allan and Terry, Milton E.},
  journal={Biometrika},
  volume={39},
  number={3/4},
  pages={324--345},
  year={1952},
  publisher={Oxford University Press}
}

@inproceedings{burch2018aivat,
  title={{AIVAT}: A New Variance Reduction Technique for Agent Evaluation in Imperfect Information Games},
  author={Burch, Neil and Schmid, Martin and Morav{\v{c}}{\'\i}k, Matej and Morrill, Dustin and Bowling, Michael},
  booktitle={Proceedings of the AAAI Conference on Artificial Intelligence},
  volume={32},
  pages={949--956},
  year={2018}
}

@misc{cmu2015claudico,
  author={{Carnegie Mellon University}},
  title={Pros Rake In More Chips Than Computer Program During Poker Contest},
  year={2015},
  month={May},
  howpublished={\url{https://www.cmu.edu/news/stories/archives/2015/may/poker-pros-rake-in-more-chips.html}},
  note={News release on the Brains vs.\ Artificial Intelligence match against Claudico}
}

@inproceedings{bakhtin2023diplodocus,
  title={Mastering the Game of No-Press {Diplomacy} via Human-Regularized Reinforcement Learning and Planning},
  author={Bakhtin, Anton and Wu, David J. and Lerer, Adam and Gray, Jonathan and Jacob, Athul Paul and Farina, Gabriele and Miller, Alexander H. and Brown, Noam},
  booktitle={International Conference on Learning Representations (ICLR)},
  year={2023}
}

@misc{coulom2008bayeselo,
  title={Bayeselo: Bayesian {Elo} Rating},
  author={Coulom, R{\'e}mi},
  year={2005},
  note={Software},
  howpublished={\url{https://www.remi-coulom.fr/Bayesian-Elo/}}
}

\appendix
\section{Player Backgrounds}
\label{appx:players}

\textbf{Victor Haghani} - Former fixed-income arbitrage trader at Salomon Brothers, co-founding partner of LTCM and CIO of Elm Wealth.

\textbf{Eric Rosenfeld} - Former Head of Government Bond trading at Salomon Brothers and co-founding partner of LTCM. Former professor at HBS, MIT and Yale.

\textbf{Pete Muller} - Founder of PDT Partners and Chalkstream, World Poker Tour finalist and musician. 

\textbf{Jeffrey Rosenbluth} - Former co-head of fixed-income Arbitrage at Salomon Brothers.

\textbf{Aaron Brown} - Former Chief Risk Officer at AQR Capital and professor at NYU and Columbia. Author of books on poker, trading and risk. 

\textbf{Larry Bernstein} - Former fixed-income trader at Salomon Brothers and co-head of fixed-income at Citadel.

\textbf{William Montgomery} - Former fixed-income trader at Salomon Brothers and private investor. 

\textbf{Richard Leahy} - Former co-head of Mortgage Securities at Salomon Brothers and co-founding partner of LTCM.

\textbf{Rob Stavis} - Former co-head of fixed-income arbitrage at Salomon Brothers and partner at Bessemer Venture Partners.

\textbf{Peter Hirsch} - Former Salomon Brothers fixed-income trader at Citi and private investor.

\section{Official Salomon Brothers Liar's Poker Rules}
\label{appx:lp_rules}

For a full description of Liar's Poker rules, visit \url{https://elmwealth.com/wp-content/uploads/2021/11/liars.poker-rules.pdf}. Note that our implementation supports any digit cardinality and hand length, not just 8x10. We did not use any of the bonus bids, but in practice they are infrequently realized. Below are some excerpts to illustrate the relevant rules:

\begin{quote}

\textit{Play begins as one player makes the opening bid. A typical bid might be ``5 sevens.'' This means that the player estimates that the total number of sevens in all players' numbers is at least 5. He need not have all 5 sevens in his own number. The turn then passes clockwise to the next player on the left. For his turn, each player must either make a stronger bid or challenge the previous bid. A bid is stronger if it calls for at least the same number of occurrences of a higher rank (e.g., ``5 nines'') or a greater number of occurrences (e.g., ``6 threes''). The zero is considered the highest rank (usually referred to as ``ten'' as in ``7 tens'').}

\textit{Eventually, a bid will be challenged by all the remaining players. At this time, each player reveals how many of the selected rank he has. If the total number equals or exceeds the number bid, the bidder wins one unit from each of the other players. If the bid is not made, then the bidder loses one unit to each of the other players. Whether or not the bid is made, the final bidder is the first bidder in the next round.}

\textit{The most important enhancement of the basic game is the right of rebidding. If a player's bid is challenged by all of the other players, he has the option of playing this bid or of making a new, stronger bid. However, only one rebid is allowed.}

\textit{If this new bid is also challenged by all the players, the bidding then stops and this new bid is the final bid. If this new bid is not challenged by all of the remaining bidders and one of them makes a stronger bid, the bidding continues with each player---including the bidder who just made a rebid---having the right to rebid if challenged all the way around.}

\textit{The allowance of rebids greatly extends the strategic scope of Liar's Poker. The necessity to bluff and determine others' bluffs is a major feature of the game.}

\end{quote}

A formal representation of this game follows.

A round of Liar's Poker is played between \( N \) players, indexed by \( \ell \in \{1, \ldots, N\} \). At the beginning of the round, each player receives a private hand of $H$ digits, each taking a value chosen uniformly at random from $\{ 1 \ldots D \}$. More compactly, each player's hand can be represented by a random vector of counts for each digit, \( X_{\ell} = (X_{\ell 1}, \ldots, X_{\ell D}) \), drawn from a multinomial distribution with $H$ trials, $D$ categories, and probability $1/D$ of drawing any given category in a given trial. The original game is played using the serial numbers on dollar bills (i.e., $D = 10$ and $H=8$, where a 0 digit on the bill means 10), but the game soon changed to randomly generated numbers.

Aggregating across all players gives the global count vector \( S = \sum_{\ell=1}^N X_\ell \), where \( S_j \) denotes the total number of occurrences of digit \( j \) across all hands. A bid is defined as an ordered pair \( (q, j) \) of a count $q$ and a digit $j$, interpreted as the claim that \( S_j \ge q \); for example, the bid $(4, 7)$ (“four sevens”) corresponds to the claim that the digit seven appears at least four times in the union of all players' hands. At the beginning of the round, one player will propose an opening bid. Players then take turns choosing an action, which may be one of two options: either to ``challenge'' the current bid, signaling that they do not believe the bid's corresponding inequality holds; or to issue a stronger bid \( (q', j') \succ (q, j) \), where we define the ordering \( (q', j') \succ (q, j) \) iff \( q' > q \) or \( (q' = q \text{ and } j' > j) \), i.e., bids are ordered lexicographically by count, then digit.

Eventually, some bid $(q, j)$ will be challenged by all players. At this point, the player who proposed the challenged bid may choose either to proceed with a count, in which all players reveal their hands, resolving the round and computing payout depending on whether the event $S_j \geq q$ holds; or they may choose to rebid, i.e., to propose a stronger bid $(q', j') \succ (q, j)$, and continue playing. The rebid option is only available if the challenged bid $(q, j)$ did not itself result from a rebid. Like other bids, a rebid must be challenged by all other players for the round to end. Upon resolution, players are paid out based on the final bid $(q, j)$. If the bid is correct, i.e., \( S_j \ge q \), the bidder gains one unit from each opponent; otherwise, the bidder pays one unit to each opponent.

\section{Game Size}
\label{appx:state_space}

We measure the size of Liar's Poker by counting its decision histories, information sets, and game states. All three are built from two quantities: the number of distinct hands a single player can hold, and the number of distinct public bid histories at which some player must act. Throughout, we consider an $H$x$D$ $N$-player configuration (Section~\ref{sec:lp}).

\paragraph{Hands.} Since the order of digits within a hand is irrelevant, a hand is determined by its count vector $X_\ell \in \mathbb{Z}_{\geq 0}^D$ with $\sum_{j} X_{\ell j} = H$. By a standard stars-and-bars argument, the number of isomorphic hands for a single player is $h = \binom{H + D - 1}{D - 1}$.

\paragraph{Decision histories.} There are $B = H \cdot D \cdot N$ distinct bids, which are totally ordered by $\succ$; we index them by $b \in \{1, \dots, B\}$, so that $b' > b$ iff bid $b'$ is stronger than bid $b$. After the opening bid, the public history determines a state $(b, c, z)$, where $b$ is the current bid, $c \in \{0, \dots, N-1\}$ is the number of challenges made against it so far, and $z \in \{0, 1\}$ indicates whether $b$ is a rebid; the subtree below a history depends only on this state. Let $g(b, c, z)$ denote the number of decision histories (non-terminal histories at which some player must act) in the subtree rooted at state $(b, c, z)$, including the root itself if it is a decision history, and write $G_z(b) = \sum_{b' > b} g(b', 0, z)$.

Consider first an original bid, $z = 0$. While $c < N - 1$, the next player acts, and either challenges, incrementing $c$, or raises to any stronger bid $b' > b$, giving
\begin{equation*}
g(b, c, 0) = 1 + g(b, c + 1, 0) + G_0(b), \qquad c = 0, \dots, N - 2.
\end{equation*}
Once all $N - 1$ opponents have challenged, the bidder acts, and either calls for a count, ending the round, or submits a rebid, so that $g(b, N - 1, 0) = 1 + G_1(b)$. We count every non-terminal history as a decision history, regardless of how many actions are legal; in particular, this includes the forced challenges against the maximum bid $B$ and the forced count once $B$ has been fully challenged, as in standard implementations that treat forced moves as single-action decisions. Unrolling over $c$,
\begin{equation}
\label{eq:orig}
g(b, 0, 0) = (N - 1)\bigl(1 + G_0(b)\bigr) + 1 + G_1(b).
\end{equation}
A rebid follows the same recursion, $g(b, c, 1) = 1 + g(b, c + 1, 1) + G_0(b)$ for $c < N - 1$, where a raise over a rebid is itself an original bid (hence $G_0$); but a fully challenged rebid may not itself be followed by a further rebid, so the round ends with a count and $g(b, N - 1, 1) = 0$. Hence
\begin{equation}
\label{eq:rebid}
g(b, 0, 1) = (N - 1)\bigl(1 + G_0(b)\bigr).
\end{equation}
Since no bid exceeds $B$, $G_0(B) = G_1(B) = 0$. Adding the opening bidder's decision, the total number of decision histories is
\begin{equation*}
P_B = 1 + \sum_{b = 1}^{B} g(b, 0, 0),
\end{equation*}
which we compute by iterating \eqref{eq:orig} and \eqref{eq:rebid} backward from $b = B$. We verified this recursion against brute-force enumeration of the game tree for small configurations. (The analogous recursion counting completions instead gives the number of terminal bid histories, which is smaller than $P_B$ by a factor of $1.6$ for $N = 2$, $2.7$ for $N = 3$, and $4.8$ for $N = 5$.)

\paragraph{Information sets and game states.} Bid histories are public and determine which player acts, so an information set is a pair of the acting player's hand and a decision history, and the number of information sets is $h \cdot P_B$. A game state additionally specifies every player's hand, so the number of non-terminal game states (excluding the initial chance node) is $h^N \cdot P_B$.

\paragraph{Results.} \Cref{tab:state_space} reports $B$, $h$, $P_B$, and the resulting numbers of information sets and game states for each game configuration considered in this work.

\begin{table}[h]
\centering
\small
\caption{Game size for the Liar's Poker configurations studied in this work, including the original 8x10 game. Information sets are the number of isomorphic hands $h$ for a single player multiplied by the number of decision histories $P_B$; game states are $h^N \cdot P_B$.}
\vspace{2mm}
\label{tab:state_space}
\begin{tabular}{lrrrrr}
\toprule
Configuration & $B$ & Hands $h$ & Decision histories $P_B$ & Information sets & Game states \\
\midrule
3x3 2-player & 18  & 10     & $3.9 \times 10^{7}$   & $3.9 \times 10^{8}$   & $3.9 \times 10^{9}$ \\
3x3 3-player & 27  & 10     & $3.0 \times 10^{15}$  & $3.0 \times 10^{16}$  & $3.0 \times 10^{18}$ \\
5x5 2-player & 50  & 126    & $9.3 \times 10^{20}$  & $1.2 \times 10^{23}$  & $1.5 \times 10^{25}$ \\
8x10 3-player & 240 & 24,310 & $2.0 \times 10^{137}$ & $4.8 \times 10^{141}$ & $2.9 \times 10^{150}$ \\
8x10 5-player & 400 & 24,310 & $1.7 \times 10^{306}$ & $4.2 \times 10^{310}$ & $1.5 \times 10^{328}$ \\
\bottomrule
\end{tabular}
\end{table}

\section{Solly-A Architecture and Training Configuration}
\label{appx:training}
\label{appx:reduced_version_training}

The information tensor of the Liar's Poker game, which serves as the policy network's input layer, encodes the actor's hand (in raw digits) and position, a one-hot encoded history of each player's bids, and a one-hot encoded history of each player's challenges, a bit representing the rebid state, and a bit representing whether or not the trajectory is terminal. The output layer is given by the number of maximum number of allowed bids plus one for the challenge move. As the game size determines the number of possible bids and challenges, these tensors scale by game size and set a minimum reasonable network architecture configuration. 

We used a multi-layer perceptron (MLP) consisting of a shared torso with 2 hidden layers of size 256 and separate policy and value heads. For context, the state representation tensor of the 3x3 3-player game is of length 170. We set the maximum trajectory length to 10 for 2-player scenarios and 15 for 3-player scenarios. We set all action probabilities below 3\% to zero during game play and discretized the non-zero values to a 32 value grid (see the supplementary materials to \citet{Stratego}) to avoid low-probability, catastrophic moves allowed by the softmax function during inference. We used the Adam optimizer without momentum ($\beta_1 = 0$), following the OpenSpiel R-NaD default: gradient play in games is prone to cyclic dynamics \citep{balduzzi18a}, and positive momentum amplifies them and can cause divergence \citep{gidel19a}. We tested and found that a learning rate of 0.00005 was ideal for the game sizes we trained. 

To expand R-NaD to a multi-player game, we implemented both a direct and a generalized extension of the algorithm. In the direct baseline, we kept the value head a scalar and maintained the identical regularization scaling from the 2-player version. In the generalized extension, we expanded the value head to dimension $N$ to track independent player-position values, and scaled the opponents' regularization terms by $-\frac{1}{N-1}$ to force each entropy window's regularized game to remain strictly zero-sum. Empirically, both methods produced the same long-term best response score, though the generalized zero-sum implementation converged faster. Regardless, as R-NaD's outer loop updates the fixed policy target at the end of each window, the KL divergence penalty naturally decreases, and the zero-sum reward structure of the original game (either {2, -1, -1} or {-2, 1, 1} depending on the outcome) ultimately dominates the total reward. Our finding that the direct extension of R-NaD does indeed converge toward an empirically effective policy in multi-player as target policies are updated is an interesting, if unexpected, result of this work. We report on Solly-A agents built with the direct extension in the body. 

We trained Solly-A agents on various Mac machines with 8-24GB of RAM and M2 and M4 chips. The tasks were performed on CPUs only. Some preparatory testing and development was done on the Columbia Graduate School of Business computing cluster's Linux CPUs. Training with our environment and network/batch sizes proceeded at about 5 iterations/sec, and we ran 3x3 2-player to 1.6M iterations ($\sim$3 days), 5x5 2-player to 3.2M iterations ($\sim$1 week), and 3x3 3-player to 9.3M iterations ($\sim$3 weeks). 

We highlight the hyperparameters we used for Solly-A in Table \ref{tab:parameters_reduced}. Non-reported parameters are the default R-NaD configurations in OpenSpiel v1.5. 

\begin{table}[h!]
    \centering
    \small
    \begin{subtable}[t]{.45\textwidth}
        \begin{tabular}[t]{l|c}
            \multicolumn{2}{c}{\textbf{Solly-A Agent Training}} \\ \hline
             hand encoding & raw digits \\ \hline
             RL algorithm & R-NaD \\ \hline
             network & MLP  \\ \hline
             policy update type & NeuRD \\ \hline
             advantage estimator & V-Trace \\ \hline
             policy\_network\_layers & [256, 256] \\ \hline
             learning\_rate & 0.00005 \\ \hline
             batch\_size & 256 \\ \hline
             max\_trajectory & 10 (3x3 2-player) \\
                                    & 10 (5x5 2-player) \\
                                    & 15 (3x3 3-player) \\ \hline
             total training steps & 1.65M (3x3 2-player) \\
                                    & 3.2M (5x5 2-player) \\
                                    & 9.3M (3x3 3-player) \\ \hline 
             entropy\_schedule\_repeats & (1,) \\ \hline
             entropy\_schedule\_size & (20000,) \\ \hline
             eta\_reward\_transform & 0.2 \\ \hline
             c\_vtrace & 1.0 \\ \hline
             Adam $\beta_1$ & 0 \\
             Adam $\beta_2$ & 0.999 \\ 
             Adam $\epsilon$ & $1 \times 10^{-7}$ \\ \hline
             NeuRD beta & 2.0 \\ 
             NeuRD clip & 10,000 \\ \bottomrule
             \multicolumn{2}{c}{} \\ 
             \multicolumn{2}{c}{\textbf{Solly-A Best Response Training}} \\ \hline
             RL algorithm & PPO \\ \hline
             Network & MLP \\ \hline
             policy\_network\_layers & [512, 512, 256] \\ \hline
             batch\_size & 512 \\ \hline
             trajectory\_max & 60 \\ \hline
             n\_cycles & 3000 \\ \hline
             
             learning\_rate & 0.0001 \\ \hline
             ent\_coefficient training & 0.01 \\ \hline
             clip\_epsilon & 0.2 \\ \bottomrule
        \end{tabular}
    \end{subtable}
    \vspace{3mm}
    \caption{Training configurations for Solly-A agents and their best responses in the reduced-format games.}
    \label{tab:parameters_reduced}
\end{table}

\section{Implementation details for Solly-B}
\label{appx:sollyb}

\subsection{Variance of the NeuRD and policy-gradient estimators}
\label{appx:variance}

This appendix derives the variance comparison summarized in Section~\ref{sec:method_8x10}, using the notation of Section~\ref{sec:methodology}. As in the main text, we first work in the tabular setting, where the logits $y(s, a)$ of $\pi(\cdot \mid s)$ are themselves the parameters, and then discuss how the analysis carries over to a neural network policy.

\paragraph{Idealized updates.} The idealized NeuRD and softmax PG updates increment each logit by
\begin{equation}\label{eq:tabular_updates}
\Delta_{\mathrm{NeuRD}}(s, a) \;=\; d^{\pi}(s)\, A^{\pi}(s, a), \qquad
\Delta_{\mathrm{PG}}(s, a) \;=\; d^{\pi}(s)\, \pi(a \mid s)\, A^{\pi}(s, a).
\end{equation}
$\Delta_{\mathrm{PG}}(s, a)$ is exactly the gradient of the acting player's expected return with respect to $y(s, a)$, by the policy gradient theorem; $\Delta_{\mathrm{NeuRD}}$ is not the gradient of any objective, and instead moves every action's logit by its advantage regardless of how likely the action is.

\paragraph{Sampled estimators.} From self-play we observe, for each decision $i$, the information state $s_i$, a single sampled action $a_i \sim \pi(\cdot \mid s_i)$, and the acting player's return $G_i$ from that decision onward; let $v(s_i)$ denote the learned value baseline and $\delta_i = G_i - v(s_i)$. Since each information state is reached at most once per trajectory, with probability $d^{\pi}(s)$, summing the per-decision estimates below over a self-play trajectory gives an unbiased estimate of the corresponding update in \cref{eq:tabular_updates}; we therefore analyze a single decision, conditioned on $s_i = s$.

\paragraph{NeuRD.} NeuRD needs an advantage estimate for every action, but only $a_i$ is observed. Correcting for this via importance sampling, the quantity
\begin{equation*}
\hat A(s, a) \;=\; \mathbf{1}[a = a_i]\, \frac{\delta_i}{\pi(a_i \mid s)}
\end{equation*}
is the per-action learning target that v-trace supplies to R-NaD, and the NeuRD estimate increments logit $y(s, a)$ by $\hat\Delta_{\mathrm{NeuRD}}(s, a) = \hat A(s, a)$. Its conditional mean is $Q^{\pi}(s, a) - v(s) = A^{\pi}(s, a) + \big(V^{\pi}(s) - v(s)\big)$; the baseline error is the same for every action, so it shifts all logits at $s$ equally and leaves the policy unchanged. The importance weights, however, introduce variance. By Jensen's inequality, $\mathbb{E}[\hat A(s, a)^2] = \mathbb{E}[\delta^2 \mid s, a] / \pi(a \mid s) \geq \big(Q^{\pi}(s, a) - v(s)\big)^2 / \pi(a \mid s)$, so with an exact baseline $v = V^{\pi}$,
\begin{equation*}
\mathrm{Var}\big[\hat A(s, a)\big] \;\geq\; \frac{1 - \pi(a \mid s)}{\pi(a \mid s)}\, A^{\pi}(s, a)^2,
\end{equation*}
with equality when the advantage is known exactly, as in the main text. Summed over actions under a uniform policy, this equals $(|\mathcal{A}| - 1) \sum_a A^{\pi}(s, a)^2$. The variance therefore scales linearly in $|\mathcal{A}|$ for a diffuse policy, and near convergence, as the probability of dominated actions goes to zero, the coefficient $1 / \min_a \pi(a \mid s)$ grows arbitrarily large.

Idealized magnetic mirror descent \citep{sokota2023unified} has the same issue: its update also moves every action by its value, and from self-play samples the authors estimate these values with the same importance weighting, noting that it ``causes unbounded gradients.''

\paragraph{Softmax PG.} The standard policy gradient estimator with a value baseline, $\nabla_y \log \pi(a_i \mid s)\, \delta_i$, increments logit $y(s, a)$ by
\begin{equation*}
\hat\Delta_{\mathrm{PG}}(s, a) \;=\; \big(\mathbf{1}[a = a_i] - \pi(a \mid s)\big)\, \delta_i,
\end{equation*}
whose conditional mean is $\pi(a \mid s)\big(Q^{\pi}(s, a) - v(s)\big) - \pi(a \mid s)\big(V^{\pi}(s) - v(s)\big) = \pi(a \mid s)\, A^{\pi}(s, a)$ for any baseline. (Here, unlike for NeuRD, a baseline error would enter in proportion to $\pi(a \mid s)$ rather than uniformly, so the $-\pi(a \mid s)\, \delta_i$ term is needed for unbiasedness; with the exact advantage used in the main text, the indicator term alone suffices.) There is no importance weight: since $\big(\mathbf{1}[a = a_i] - \pi(a \mid s)\big)^2 \leq \mathbf{1}[a = a_i] + \pi(a \mid s)^2$, summing over actions gives
\begin{equation*}
\sum_{a \in \mathcal{A}} \mathbb{E}\big[\hat\Delta_{\mathrm{PG}}(s, a)^2\big] \;\leq\; 2\, \mathbb{E}_{a \sim \pi(\cdot \mid s)}\big[\delta^2 \mid s, a\big],
\end{equation*}
a policy-weighted average that depends on neither $|\mathcal{A}|$ nor $\min_a \pi(a \mid s)$. Comparing with \cref{eq:tabular_updates}, the two methods differ only in whether the logit of action $a$ is updated with weight $1$ or with weight $\pi(a \mid s)$, and this weight exactly cancels the importance weight $1 / \pi(a \mid s)$ that drives NeuRD's variance.

\paragraph{Relationship to the neural network case.} With a neural network policy $\pi_w$ whose logits $y_w(s, a)$ depend on parameters $w$, both methods are applied by treating the logit increments above as the negative gradient of the loss with respect to the logits, and backpropagating: the parameter update at decision $i$ is $\hat g = \sum_{a} \nabla_w y_w(s_i, a)\, \hat\Delta(s_i, a)$, where $\hat\Delta$ is $\hat\Delta_{\mathrm{NeuRD}}$ or $\hat\Delta_{\mathrm{PG}}$. For softmax PG this is the familiar $\nabla_w \log \pi_w(a_i \mid s_i)\, \delta_i$, an unbiased estimate of the true policy gradient $\nabla_w J$. For NeuRD this is exactly R-NaD's policy loss, $-\sum_a y_w(s_i, a)\, \mathrm{sg}[\hat A(s_i, a)]$, up to two implementation details: R-NaD mean-centers the logits at each state, which in the tabular case is a uniform shift that does not change the policy, and it applies the $\beta$ gate described in Section~\ref{sec:method_8x10}. Two differences from the tabular analysis remain. First, because parameters are shared, an update at one $(s, a)$ also moves other logits, so the network does not apply the increments $\Delta(s, a)$ exactly; the tabular analysis characterizes the target each update pushes toward, not the resulting change in policy. Second, the variance of the parameter update is the variance of $\hat\Delta(s_i, \cdot)$ mapped through the Jacobian $\nabla_w y_w(s_i, \cdot)$, which does not depend on the sampled action; the $1/\pi$ scaling of NeuRD therefore carries over to the parameter update for any non-degenerate Jacobian. Figure~\ref{fig:snr-vs-exploitability} accordingly reports the variance of the logit-space updates $\hat\Delta$, which isolates the estimator from the particular network parametrization.

\subsection{Advantages of low-probability actions}
\label{appx:a_vs_pi}

\begin{figure}[h]
\centering
\input{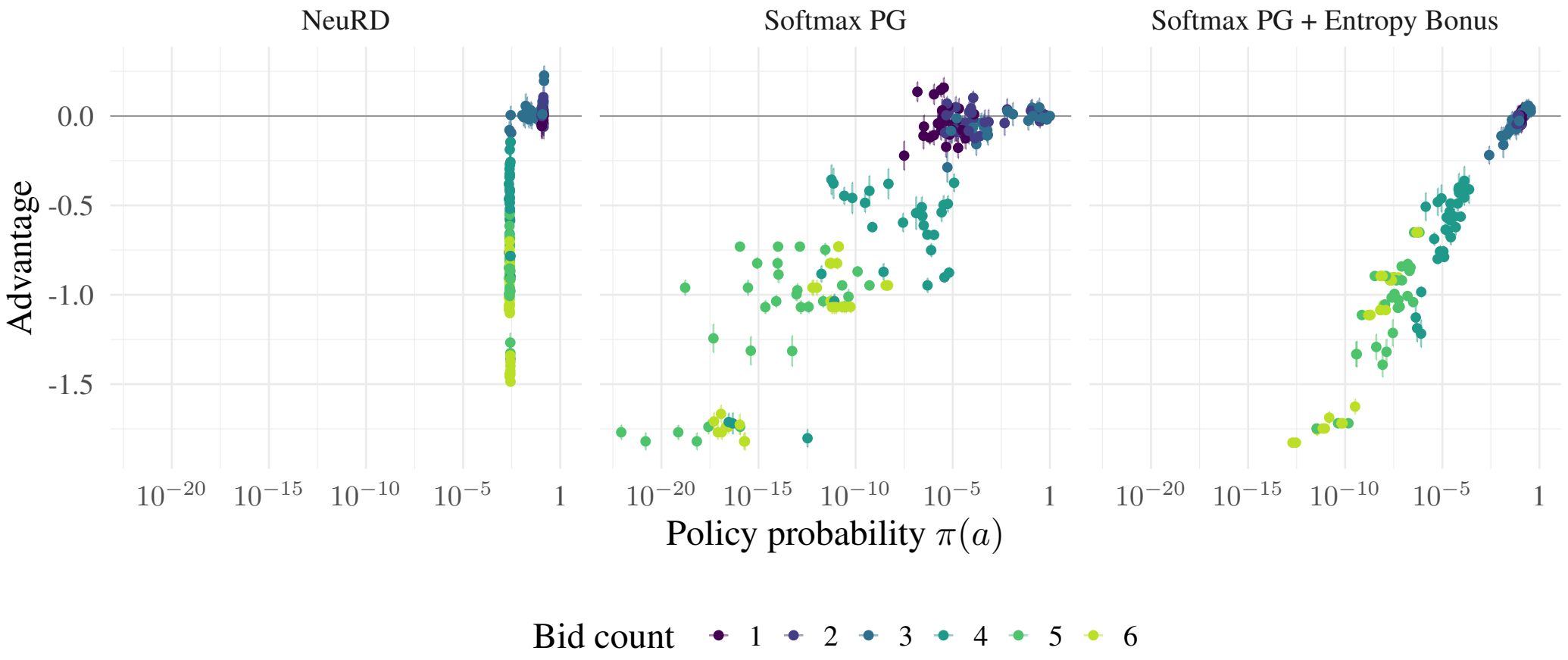}
\caption{Advantage $A^{\pi}(s, a)$ against policy probability $\pi(a \mid s)$ for every opening bid in the 3x3 2-player game, for agents trained with NeuRD, softmax PG, and softmax PG with an entropy bonus. Advantages are estimated via Monte-Carlo. Each point is one (hand, bid) pair, colored by the bid's count; error bars are 95\% confidence intervals.}
\label{fig:a_vs_pi}
\end{figure}

Section~\ref{sec:method_8x10} demonstrates the value of adding an entropy bonus to Softmax PG, and discusses the mechanism as low-probability actions having no gradient signal even under high advantage.

Figure~\ref{fig:a_vs_pi} studies this phenomenon by examining the advantages and probabilities of opening bids, for the converged policies trained using each algorithm -- NeuRD, Softmax PG, and Softmax PG with entropy bonus. Each point corresponds to a (hand, bid) (i.e., (observation, action)) pair, plotting the advantage of the bid versus its probability given the hand. Advantages are estimated via Monte-Carlo rollouts, and plotted along with 95\% confidence intervals.

Without an entropy bonus, softmax PG drives probabilities as low as $10^{-22}$, and six bids with probability between $10^{-7}$ and $10^{-4}$ have a statistically significantly positive advantage. These are the collapsed actions discussed in Section~\ref{sec:method_8x10}: the PG update for an action is proportional to its probability, so they receive almost no gradient despite being profitable. With the entropy bonus, advantage increases roughly monotonically in $\pi$, no bid has significantly positive advantage after multiple-testing correction, and the actions with the lowest probability are those with the most negative advantage.

The NeuRD plot also serves to illustrate some of NeuRD's shortcomings: the $\beta$ threshold keeps every action's probability above $2 \times 10^{-3}$, and also limits the maximum probability assigned to any action. As a result, bids with large negative advantages still have significant aggregate probability mass, and the policy is unable to increase mass on high advantage bids that are limited by the probability ceiling.

\subsection{Training Algorithm}

Algorithm~\ref{alg:rnad_pg} gives the training procedure for Solly-B. It keeps the R-NaD scaffolding (reward transform, target-network critic, v-trace bootstrap) and changes only the policy update, replacing NeuRD with the softmax policy gradient plus an entropy bonus $\mathcal{H}$ computed over legal actions; advantages $A_t$ are treated as constants when differentiating $\mathcal{L}_\pi$. Trajectories are generated by the current policy and we take a single gradient step per batch, so training is fully on-policy and no importance correction is needed.

\begin{algorithm}[h]
\caption{R-NaD with softmax PG and entropy regularization (Solly-B)}
\label{alg:rnad_pg}
\begin{algorithmic}[1]
\Require Number of players $N$; policy-value network $(\pi_w, v_w)$; target network $\bar w \gets w$; reference policy $\pi_{\mathrm{reg}} \gets \pi_w$; reward-transform weight $\eta$; entropy coefficient $c_H = 0.05$; number of training steps $K$; reference update interval $\Delta$
\For{$k = 1, 2, \dots, K$}
  \State Generate a batch of 256 trajectories by self-play, with all $N$ seats acting according to $\pi_w$; store legal-action masks
  \For{each trajectory and each player $\ell$}
    \State Transform rewards: $\tilde r^\ell_t = r^\ell_t - \eta \log \frac{\pi_w(a_t \mid s_t)}{\pi_{\mathrm{reg}}(a_t \mid s_t)}$ at player $\ell$'s decisions, plus $\frac{\eta}{N-1} \log \frac{\pi_w(a_t \mid s_t)}{\pi_{\mathrm{reg}}(a_t \mid s_t)}$ at each opponent's decisions, where $r^\ell_t$ is player $\ell$'s game reward at step $t$
    \State Compute v-trace value targets $\hat v_t$ for player $\ell$ from $\tilde r^\ell$, bootstrapping with $v_{\bar w}$; let $G_t$ be the corresponding v-trace return accrued \emph{after} player $\ell$'s decision at step $t$, i.e.\ excluding the transformed term at step $t$ itself
    \State Advantage at player $\ell$'s decisions: $A_t = -\eta \log \frac{\pi_w(a_t \mid s_t)}{\pi_{\mathrm{reg}}(a_t \mid s_t)} + \big(G_t - v_{\bar w}(s_t)\big)$, so the step-$t$ regularizer is counted exactly once
  \EndFor
  \State $\mathcal{L}_\pi = -\mathbb{E}_t\big[\log \pi_w(a_t \mid s_t)\, A_t\big] - c_H\, \mathbb{E}_t\big[\mathcal{H}\big(\pi_w(\cdot \mid s_t)\big)\big]$
  \State $\mathcal{L}_v = \mathbb{E}_t\big[(v_w(s_t) - \hat v_t)^2\big]$
  \State Take one Adam step on $\mathcal{L}_\pi + \mathcal{L}_v$, with linear learning-rate warmup over the first 2,000 steps
  \State Update target network $\bar w$ toward $w$ (Polyak averaging)
  \If{$k \bmod \Delta = 0$}
    \State $\pi_{\mathrm{reg}} \gets \pi_{\bar w}$ \Comment{R-NaD fixed-point step}
  \EndIf
\EndFor
\end{algorithmic}
\end{algorithm}

\subsection{Architecture}
\label{appx:architecture}

As noted in \cref{sec:method_8x10}, scaling R-NaD to 8x10 5-player Liar's Poker requires techniques that work for much larger state and action spaces. The key algorithmic changes are described in \cref{sec:method_8x10}, and are necessary for good performance in these regimes, as evidenced by our ablations. However, we also find that enforcing various inductive biases in the architecture also promotes convergence to good policies. Here we describe the specific architecture of Solly-B:

\textbf{Factored policy head.} Rather than learning an independent logit for each action with a linear output layer, we compute the logit of action $a$ as a scaled dot product $y_w(s, a) = u(s)^\top \kappa(\phi_a)/\sqrt{m}$, where $u(s)$ is an $m$-dimensional query produced from the torso, $\phi_a$ is a fixed feature vector describing the action (a challenge indicator, the normalized bid count, and a one-hot encoding of the bid digit), and $\kappa$ is a small MLP shared across actions that maps $\phi_a$ to an $m$-dimensional key. Neighboring bids such as $(q, j)$, $(q+1, j)$, and $(q, j+1)$ therefore share parameters instead of competing for independent weights, while the output shape and cost are the same as a flat head: the torso is evaluated once and the head is a single matrix product.

\textbf{Compact observation.} We replace the flattened one-hot bid and challenge histories with a structured summary of the public state: whether a bid has been made, the current bid's count and (one-hot) digit, the current bidder's seat relative to the acting player, the number of challenges to the current bid, whether it is a rebid, the bidding depth, and, for each digit, the highest count bid so far and whether a bid on it has been challenged. The private hand is encoded as a per-digit histogram rather than a sequence of digits. At 8x10 3-player this reduces the input from 1,455 to a few dozen dimensions. We also widen the torso to five hidden layers of sizes $[512, 512, 512, 256, 256]$.

\subsection{Training Configuration}
\label{appx:full_version_training}

We trained variants with $\eta=0$ and $\eta=0.4$, and found comparable exploitability numbers: -0.033 for $\eta=0$ vs -0.053 for \(\eta = 0.4\). The minimal difference suggests that, given a sufficiently large entropy bonus, regularization towards the reference policy $\pi_{\mathrm{reg}}$ has a negligible effect. The agent we tested against humans uses the marginally better setting $\eta=0$.

The maximum trajectory length is 100 for 3-player games and 170 for 5-player games, and we measured zero truncated trajectories at length 100 for 8x10 3-player. Agents were trained for 2M steps.


We tried two architectures for the best response: a plain MLP with the same layer widths rather than the factored head, so that it is architecturally decoupled from the agent it exploits; and an MLP with the same architecture and state representation as the Solly, which we warm-start from Solly's parameters. We find that the latter yields a much stronger exploiter, uniformly across problem settings, and BR numbers reported are for that architecture.

For Solly-B, we rented NVIDIA A100-SXM4-80GB instances and vectorized the Liar's Poker environment to take advantage of the increased compute capability. A single training run of 2M steps takes approximately 15 hours, or about \$10 USD at current median GPU cloud marketplace rates. 

We highlight the hyperparameters we used for Solly-B in Table~\ref{tab:parameters_full}. Non-reported parameters are the default R-NaD configurations in OpenSpiel v1.5. 

\begin{table}[h!]
    \centering
    \small
        \begin{tabular}[t]{l|c}
            \multicolumn{2}{c}{\textbf{Solly-B Agent Training}} \\ \hline
             hand encoding & isomorphic \\ \hline
             RL algorithm & R-NaD \\ \hline
             network & Factored MLP  \\ \hline
             policy update type & Softmax PG \\ \hline
             advantage estimator & V-Trace \\ \hline
             policy\_network\_layers & [512, 512, 512, 256, 256] \\ \hline
             learning\_rate (LR) & 0.00005 \\ \hline
             LR linear warmup steps & 2,000 \\ \hline
             batch\_size & 256 \\ \hline
             max\_trajectory & 100 (8x10 3-player) \\
                                    & 170 (8x10 5-player) \\ \hline
             rnad\_steps\_per\_phase & 100 \\
             num\_phases & 20,000 \\
             $\rightarrow$ total training steps & 2M \\ \hline
             entropy\_schedule\_repeats & (1,) \\ \hline
             entropy\_schedule\_size & (2000,) \\ \hline
             eta\_reward\_transform & 0 \\ \hline
             c\_vtrace & 1.0 \\ \hline
             Adam $\beta_1$ & 0 \\
             Adam $\beta_2$ & 0.999 \\ 
             Adam $\epsilon$ & $1 \times 10^{-7}$ \\ \hline
             entropy\_coef & 0.05 \\ \bottomrule
             \multicolumn{2}{c}{} \\ 
             \multicolumn{2}{c}{\textbf{Solly-B Best Response Training}} \\ \hline
             RL algorithm & PPO \\ \hline
             Network & MLP \\ \hline
             policy\_network\_layers & [512, 512, 512, 256, 256] \\ \hline
             batch\_size & 256 \\ \hline
             trajectory\_max & 100 (8x10 3-player) \\
                            & 170 (8x10 5-player) \\ \hline
             n\_cycles & 4000 \\ \hline
             
             learning\_rate & 0.00003 \\ \hline
             ent\_coefficient training & 0.01 \\ \hline
             clip\_epsilon & 0.2 \\ \bottomrule    
        \end{tabular}
    \vspace{3mm}
    \caption{Training configurations for Solly-B agents and their best responses in the 8x10 games.}
    \label{tab:parameters_full}
\end{table}

\section{LLM Game-Play}
\label{appx:llm}

An earlier iteration of this work explored several preliminary performance tests of Solly-A playing LLMs in the reduced-format Liar's Poker in the multi-player setting. The primary test was to play Solly-A against two instances of the OpenAI o3 reasoning model. Solly-A played 1,000 hands of reduced-format Liar's Poker against the o3\footnote{o3-2025-04-16 via API} reasoning model and won 55\% of hands. We report many additional findings related to the development of LLMs for game playing including potential unintended collusion between LLMs and potential hybrid approaches that use game specific algorithms in combination with LLMs. The results were presented as a preliminary study at the 2026 ICLR Workshop on Multi-Agent Learning and Its Opportunities in the Era of Generative AI\citep{dewey2026beyond}.\footnote{This work was completed in early 2026 when these models were at the capability frontier.}

\section{Performance Breakdowns} 
\label{appx:hand_quality}

\textbf{Hand Shape.} One measure of agent quality is performance conditional on different canonical hands. For Solly-A, a three-of-a-kind hand (e.g. 222) is considered a strong hand, while a mixed hand of singles (e.g. 231) is considered the weakest. In Solly-B's 8x10 games, a 4-of-a-kind or higher hand is considered strong. Table \ref{tab:hand_quality} shows the performance of humans and Solly with each hand type. Solly's success in 8x10 hands is largely explained by its equity won on the abundant 3-of-a-kind hands, outperforming humans in both 3- and 5-player tables by a sizable difference. In the smaller 3x3 game, Solly likewise outperformed humans on 2-of-a-kind hands, which account for the majority of draws in that game size.

\begin{table}[h!]
	\begin{center}
		{\small
            \begin{subtable}{.9\textwidth}
            \begin{tabular}{cc|cc}
				\textit{\textbf{Solly-A: 3x3 3-Player}} \\
			 	\hline 
                 &\textbf{Solly \% of Hands}  &  \textbf{Solly Equity}  & \textbf{Humans Equity}\\
 				\textbf{Hand Shape} & \textbf{Realized (Expected)} &  per hand, per seat & per hand, per seat \\
				\hline   
                Singles & 21\% (22.2\%) & 0.06 & 0.005 \\
				2-of-a-kind & 65\% (66.7\%) & 0.03 & -0.22 \\
                3-of-a-kind & 14\% (11.1\%) & 0.08 & 0.13 \\
				\hline
                \\
			\end{tabular}
        \end{subtable}
        \begin{subtable}{.9\textwidth}
            \begin{tabular}{cc|cc}
				\textit{\textbf{Solly-B: 8x10 3-Player}} \\
			 	\hline 
                 &\textbf{Solly \% of Hands}  &  \textbf{Solly Equity}  & \textbf{Humans Equity}\\
 				\textbf{Hand Shape} & \textbf{Realized (Expected)} &  per hand, per seat & per hand, per seat \\
				\hline    
				Singles & 2.3\% (1.8\%) & 0.43 & -0.78\\
                2-of-a-kind & 57.0\% (61.9\%) & -0.30 & -0.29 \\
                3-of-a-kind & 31.7\% (31.2\%) & 0.44 & 0.25 \\
                4-of-a-kind & 8.0\% (4.6\%) & 1.17 & 0.33 \\
                5+ & 1.0\% (0.4\%) & 2.00 & 2.00 \\
				\hline
                \\
        
			\end{tabular}
        \end{subtable}
        \begin{subtable}{.9\textwidth}
            \begin{tabular}{cc|cc}
				\textit{\textbf{Solly-B: 8x10 5-Player}} \\
			 	\hline 
                 &\textbf{Solly \% of Hands}  &  \textbf{Solly Equity}  & \textbf{Humans Equity}\\
 				\textbf{Hand Shape} & \textbf{Realized (Expected)} &  per hand, per seat & per hand, per seat \\
				\hline    
				Singles & 2.0\% (1.81\%) & -0.20 & -0.50 \\
                2-of-a-kind & 61.2\% (61.9\%) & -0.24 & -0.18 \\
                3-of-a-kind & 31.2\% (31.2\%) & 0.23 & -0.02 \\
                4-of-a-kind & 5.0\% (4.59\%) & 1.92 & 1.61 \\
                5+ & 0.6\% (0.43\%) & -1.33 & 4.00 \\
				\hline
                \\
    
			\end{tabular}
        \end{subtable}
        }
	\end{center}
	\caption{Solly performance by hand shape bucketed by highest digit count (e.g. for 8x10, triple+pair and two triples both count as 3-of-a-kind hands). Results are pooled across table compositions. The fraction of Solly's hands realized and the expected fraction according to combinatorial calculations are provided to contextualize the impact of each hand shape on the aggregate game results.}
    \label{tab:hand_quality}
\end{table}

\textbf{Outcome type.} The rewards of multi-player Liar's Poker games are asymmetric ($+(N-1)$ for a win by bid versus $+1$ for a win by challenge in an $N$-player game). We therefore look at the 4 outcome types in Table \ref{tab:outcome_type}. Solly's equity edge over elite humans in the 3-player setting is partially attributable to its higher win rate from correct bids, for which there is an out-sized reward. Solly achieved remarkably similar outcomes compared to humans in the 5-player setting. 

\begin{table}[h!]
    \centering
    \small
    
    \begin{tabular}{cc|cccc}
         \textbf{Configuration} & \textbf{Player} & \textbf{Correct Bid} & \textbf{Correct Challenge} & \textbf{Incorrect Challenge} & \textbf{Incorrect Bid} \\ \hline
        8x10 3-player & Solly & 23.0\% & 27.7\% & 34.3\% & 15.0\% \\
                    & Humans & 17.0\% & 25.7\% & 45.7\% & 11.7\% \\ \hline
        8x10 5-player & Solly & 11.8\% & 32.8\% & 47.6\% & 7.8\% \\
                    & Humans & 11.6\% & 33.6\% & 46.0\% & 8.8\% \\ \hline
    \end{tabular}
    \vspace{2mm}
    \caption{Outcome breakdown. Every round ends with one final bid that all other players have challenged, so each seat's result falls into one of four mutually exclusive categories.}
    \label{tab:outcome_type}
\end{table}

\textbf{Rebid fraction.} As emphasized previously, the rebid feature is unique to Liar's Poker and encourages information probing and bluffing. We look at the fraction of times our agent and humans chose to rebid their original bid. In Table \ref{tab:rebids}, we display this rebid per rebid opportunity ratio by game size. Solly opts to rebid more than humans, on average, on all game sizes with the exception of 8x10 5-player. We interpret this behavior as follows. Rebidding is safe and useful at low bid counts; as the game progresses to higher counts, bluffing with the intention of rebidding later is more risky, as the desired rebid may not be available due to the high number of opponents, exposing the player to a dilemma of raising to an unsafe level or challenging a bet that they may likely lose. In the game with the largest pool of opponents (5-player with 4 humans), Solly's bids are rarely fully-challenged at low-count bid levels, as there are many opponents who are available and willing to raise, and Solly rarely gets an opportunity to use the bluff-then-rebid strategy until the round has advanced to high bid counts. Apart from this, the table shows a large variation of rebid fraction among human players (one player never rebid, while another rebid on nearly 60\% of opportunities), supporting the notion that these players employ fundamentally different strategies. Regardless, high bluffing is a consistent part of Solly's equilibrium strategy, which is one clear difference between human players and AI. 

\begin{table}[h!]
  \centering
  \begin{tabular}{lrrrr}
  \toprule
  \textbf{Game} & \textbf{Rounds} & \textbf{Solly Chose to Rebid} & \textbf{Humans Chose to Rebid} & \textbf{Human Range} \\
  \midrule
  3x3 3-player  & 100 & 35 / 61 = 57.4\%   & 15 / 65 = 23.1\%   & 0--39\% \\
  8x10 3-player & 200 & 67 / 141 = 47.5\%  & 26 / 96 = 27.1\%   & 0--47\% \\
  8x10 5-player & 200 & 36 / 115 = 31.3\%  & 44 / 122 = 36.1\%  & 0--57\% \\
  \bottomrule
  \end{tabular}
  \vspace{3mm}
  \caption{Rebids per rebid opportunity (an opportunity is a bid challenged by every other
  player that is not itself a rebid; the player can either choose to count or rebid). Human range spans the individual human players'
  rebid fraction pooled over their sessions playing that game size.}
  \label{tab:rebids}
  \end{table}

\section{BayesElo Ratings}
\label{appx:elo}

To put every human and Solly on one strength scale, pooling hands across tables with different lineups, we follow \citet{bakhtin2023diplodocus} and rate players with BayesElo \citep{coulom2008bayeselo}: a multiplayer Bradley--Terry model \citep{bradley1952rank}, fit jointly to all hands, with a fitted advantage for each seat. We refer to those works for the model and describe only how we adapt it to Liar's Poker.

\textbf{Data.} We rate the deployed Solly-B checkpoints (one 3-player agent, one 5-player agent) against the humans they faced in the in-person sessions. Each Solly agent is treated as a single player. There are 100 hands per table size (3-player: 2 humans vs.\ 1 Solly; 5-player: 4 humans vs.\ 1 Solly). Players are labeled as in Table~\ref{tab:elo_main}. All fits use realized equity.

\textbf{Outcomes.} A round of $N$-player Liar's Poker is zero-sum, and each player's equity $u$ lies between $-(N-1)$ and $N-1$. We convert it to that player's share of the table, $(u + N - 1)/(N(N-1))$, which is non-negative and sums to one across the table, and fit BayesElo to these shares. Seats are indexed relative to the first bidder. We fit each table size separately.

\textbf{Prior and uncertainty.} BayesElo places a Gaussian prior on ratings; we use the Diplodocus setting, $\mathcal{N}(0, 350^2)$. SEs come from 1,000 bootstrap resamples of hands, with the delta method for the equity conversion below. Hands by the same player are treated as independent, so the fits ignore session and learning effects.

\textbf{From Elo to equity.} Only rating differences are identified. As in Diplodocus, the prior is centred at zero, which pins zero to the pool average (the plain mean over the players in a fit, with Solly counted once), so ratings are comparable within a table but not across tables. To express a rating in dollars, a player rated $r$ Elo, seated at an average seat among $N-1$ pool-average opponents, has expected equity per hand
\begin{equation*}
    \frac{N(N-1)\, e^{r/c}}{e^{r/c} + N - 1} - (N - 1), \qquad c = 400 \log_{10} e \approx 173.7.
\end{equation*}
Near $r = 0$ this is \$0.0184 per Elo point in 5-player (54 Elo per dollar) and \$0.0077 in 3-player (130 Elo per dollar). Because it adjusts for lineup and seat, this quantity differs from a player's raw equity per hand.

\textbf{Results.} Table~\ref{tab:elo_full} gives the full fits. In 3-player, Solly is rated second of six, about 2 SE above the pool average; Player E is clearly the weakest ($-84$ Elo, or $-\$0.59$ per hand, about 2.9 SE below average), and every other human is within about 1.3 SE of the pool average. In 5-player, every rating, including Solly's, is within about 1.3 SE of the pool average; the data cannot rank Solly against these opponents.

\begin{table}[h]
    \centering
    {\small
    \setlength{\tabcolsep}{5pt}
    \begin{tabular}{lr r r r}
        \toprule
        \textbf{Player} & \textbf{Hands} & \textbf{Raw eq./hand} & \textbf{Elo} & \textbf{Elo, \$/hand} \\
        \midrule
        \multicolumn{5}{l}{\textit{3-player, in-person (2 humans vs.\ 1 Solly)}} \\
        \textbf{Solly-B-3p} & 100 & $+0.31 \pm 0.15$ & $+32.8 \pm 16.8$ & $+0.26 \pm 0.14$ \\
        Player A & 15 & $+0.27 \pm 0.37$ & $+45.7 \pm 35.9$ & $+0.36 \pm 0.30$ \\
        Player D & 35 & $+0.09 \pm 0.23$ & $-5.5 \pm 27.8$ & $-0.04 \pm 0.21$ \\
        Player B & 50 & $0.00 \pm 0.19$ & $+13.8 \pm 26.2$ & $+0.11 \pm 0.21$ \\
        Player C & 65 & $-0.22 \pm 0.17$ & $-2.9 \pm 22.1$ & $-0.02 \pm 0.17$ \\
        Player E & 35 & $-0.69 \pm 0.18$ & $-83.9 \pm 28.7$ & $-0.59 \pm 0.18$ \\
        \midrule
        \multicolumn{5}{l}{\textit{5-player, in-person (4 humans vs.\ 1 Solly)}} \\
        Player D & 35 & $+0.46 \pm 0.40$ & $+20.2 \pm 16.3$ & $+0.38 \pm 0.32$ \\
        Player C & 100 & $+0.11 \pm 0.17$ & $+7.1 \pm 8.4$ & $+0.13 \pm 0.16$ \\
        Player B & 65 & $+0.08 \pm 0.21$ & $+4.4 \pm 10.5$ & $+0.08 \pm 0.20$ \\
        Player E & 100 & $+0.01 \pm 0.21$ & $-0.1 \pm 10.3$ & $0.00 \pm 0.19$ \\
        \textbf{Solly-B-5p} & 100 & $+0.01 \pm 0.21$ & $-0.9 \pm 9.5$ & $-0.02 \pm 0.17$ \\
        Player A & 65 & $-0.31 \pm 0.28$ & $-16.6 \pm 13.3$ & $-0.30 \pm 0.23$ \\
        Player F & 35 & $-0.40 \pm 0.30$ & $-13.9 \pm 14.6$ & $-0.25 \pm 0.26$ \\
        \bottomrule
    \end{tabular}
    }
    \vspace{2mm}
    \caption{BayesElo ratings for $8{\times}10$ Liar's Poker with prior $\mathcal{N}(0,350^2)$. Zero is the pool average of each fit; ``Elo, \$/hand'' is the rating converted to expected equity per hand at an average seat against an average table. All $\pm$ are one SE; rating SEs are bootstrapped. Rows are ordered by raw equity per hand.}
    \label{tab:elo_full}
\end{table}

\section{Best Response Evaluation}
\label{appx:best_response}

A standard measure of agent performance is the strength of a best response policy against the AI. A best response policy for a player or AI is one that maximizes that player's return against all other players \citep{ShohamLeytonBrown09}, in this case maximizing the reward against one or more copies of the Solly agent. This method provides an estimate of Solly's exploitability, and the best response score we report in this appendix is the average reward per round for the best response agent. The body reports the same quantity from Solly's side, as Solly's average equity per hand per seat; since the game is zero-sum, in the 3-player game with two Solly seats this equals $-\tfrac{1}{2}$ of the best response score. 

Best response training differs from the main training methodology in a few key ways. First, the best response agent is trained specifically to exploit a fixed training checkpoint of Solly, whereas Solly is trained to improve itself using self-play against its current, evolving policy state at each step. Since computing a best response against a fixed policy effectively reduces the complex, multi-agent environment to a stationary, partially observable Markov decision process, a more compact network architecture is sufficient. Second, each best response agent is trained in a fixed position of the game (initial bidder, second bidder, etc.), while Solly uses a shared network for all players. Since we are using a neural network to calculate the best response, it is an approximation and should be viewed as a lower bound; it is possible that an optimal exploiter could find better exploits.

To approximate exploitability, we trained best response agents with PPO \citep{schulman2017ppo}; hyperparameters are listed in the Best Response Training sections of Tables~\ref{tab:parameters_reduced} and~\ref{tab:parameters_full}. In earlier experiments, we instead trained Deep Q-Network (DQN) best responses using OpenSpiel, but PPO consistently achieved higher best response scores (i.e., found stronger exploits), and a DQN with four times the hidden layer width did not close the gap, so all reported best response results use PPO. To investigate whether the position of the player affects the strength of the best response policy, we trained a separate agent for each position. In the 3-player case, one best response agent learned while two instances of Solly played with a fixed policy.

\begin{figure}[t!]
\centering
\input{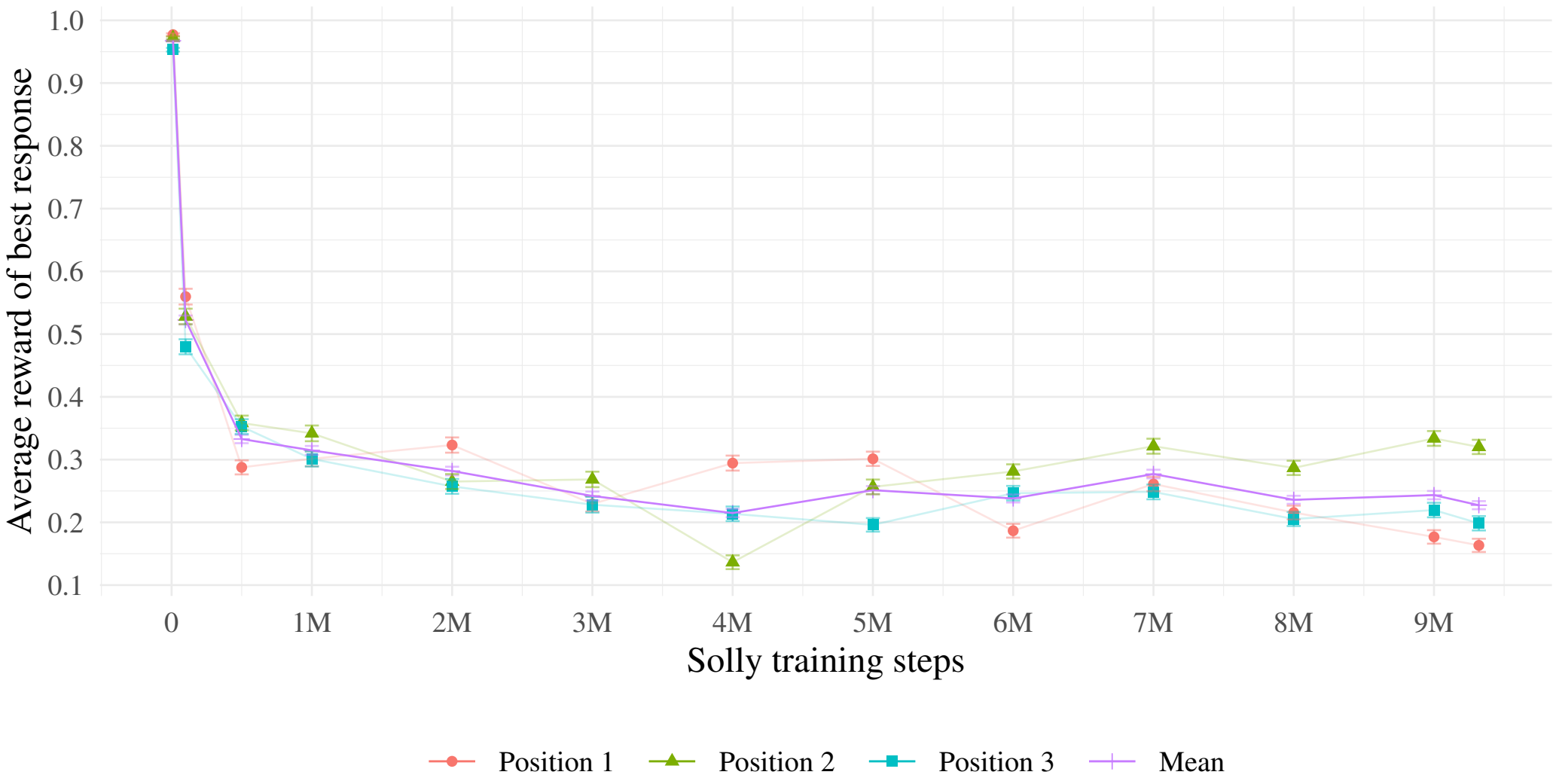}
\caption{Best response scores for the 3x3 3-player configuration against Solly training checkpoints, for a best response agent in each of the three player positions, and the mean taken over all positions. The Solly agents improve (become less exploitable by their BR) as training progresses. Error bars are 95\% confidence intervals over $5 \times 10^4$ evaluation games per position.}
\label{fig:BR_3x3x3}
\end{figure} 

We show the results for the 3x3 3-player game in Figure \ref{fig:BR_3x3x3}, which shows best response scores dropping as training advances; initially, best response agents perform well against a Solly trained for only 10k steps (average reward $\sim$1.0), falling to about 0.25 as training plateaus. For context, a player who wins every round through a successful bid (earning 2 units each time) would have a best response score of 2. The decreasing trend indicates that Solly becomes less exploitable with more self-play training. We show the scores for best response agents in each of the three fixed player positions. 

\subsection*{Exact exploitability in 3x3 2-player}
\label{appx:exact_exploitability}

For the 3x3 2-player game, the game tree is small enough to enumerate, so we compute exact exploitability following the methodology of \citet{rudolph2026reevaluating}: we evaluate the trained policy at every information state to obtain its full tabular policy, compute an exact best response for each seat over the full game tree, and report the best response's value averaged over the two seats. Since the game is zero-sum and the two seats are averaged, this is in the same units as the body's BR numbers (dollars per hand), with the sign flipped. Solly-A has an exact exploitability of \$0.169 per hand, and an agent trained on the same game with the Solly-B recipe (Softmax PG with an entropy bonus; Algorithm~\ref{alg:rnad_pg}) has an exact exploitability of \$0.046.

These values let us check the learned PPO best response. Against Solly-A, the PPO best response wins \$0.115 per hand (Section~\ref{sec:method_3x3}), about 68\% of the exact value, so the learned best response is a meaningful but loose lower bound. Both measures rank the two recipes the same way. We do not have exact values for the larger configurations, where enumeration is infeasible, and the gap between the learned and exact best response may differ there; in particular, it may grow with the number of players and the size of the action space.

\subsection*{Learned versus exact best responses}
\label{appx:br_agreement}

\begin{figure}[t]
\centering
\input{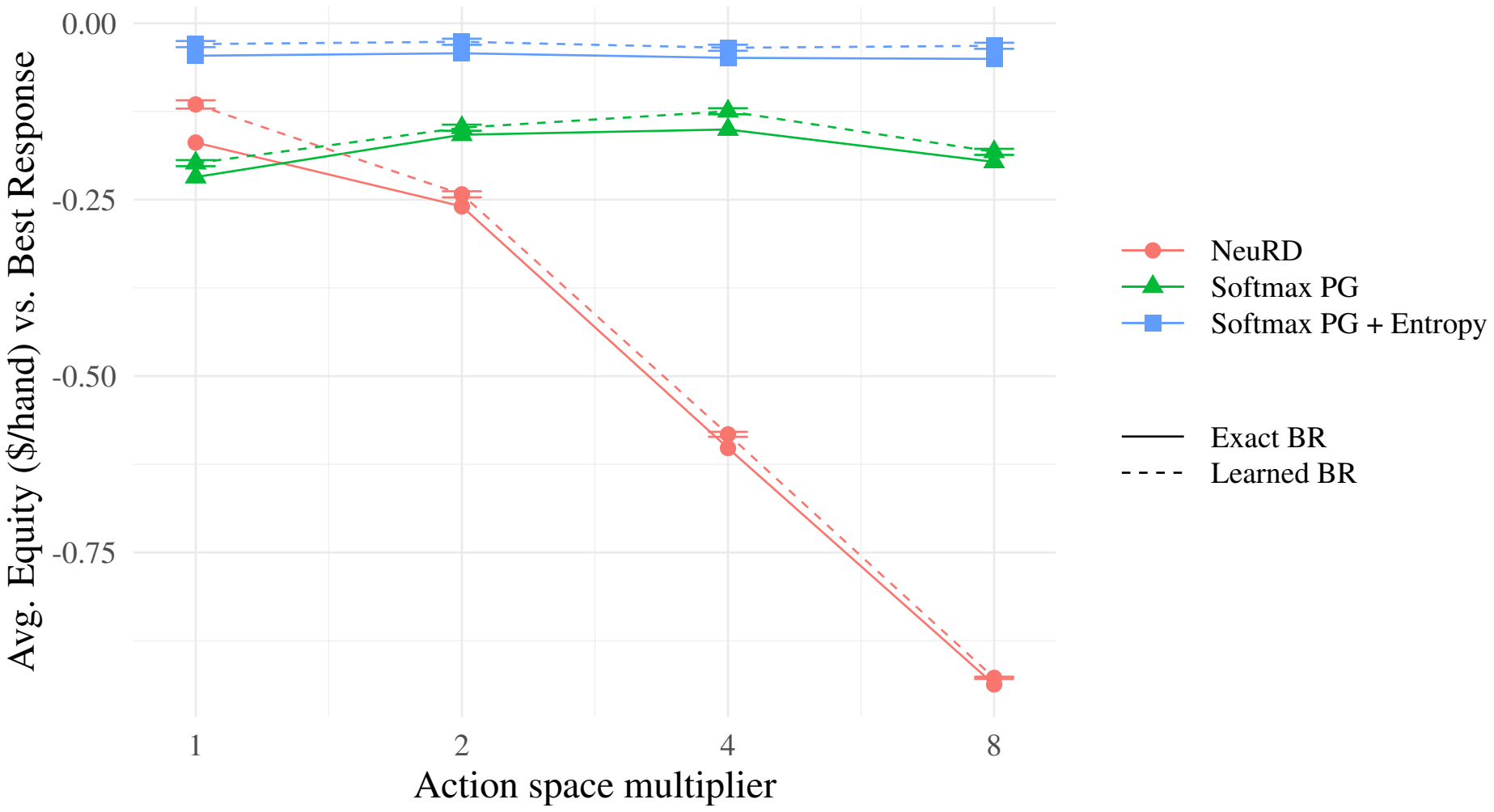}
\caption{Exploitability of the dummy-action agents of Figure~\ref{fig:neurd_vs_actions}, measured by an exact best response (solid) and by our learned post-hoc PPO best response (dashed). At $1\times$, the NeuRD agent is Solly-A. Error bars on the learned BR are 95\% confidence intervals from the reported standard errors ($10^5$ games per seat; $5 \times 10^4$ for Solly-A).}
\label{fig:br_agreement}
\end{figure}

The dummy-action experiments are small enough to compute exact exploitability at every action-space multiplier, which lets us check the learned BR pipeline used everywhere else in the paper. For each agent in Figure~\ref{fig:neurd_vs_actions}, we also train a post-hoc PPO best response against the final checkpoint, using the same procedure as for the larger games, and report the strongest BRs trained for that agent.

Figure~\ref{fig:br_agreement} compares the two. In every case the learned BR is weaker than exact, as expected, and it reproduces the qualitative conclusions: NeuRD's exploitability grows sharply with the action space, Softmax PG without the entropy bonus is flat but substantially exploitable, and Softmax PG with the entropy bonus is flat and least exploitable. The learned BR recovers 93--99\% of the exact value against NeuRD at $2$--$8\times$ and 83--94\% against Softmax PG at every multiplier, within \$0.026 per hand in both cases. The relative gap is largest for the least exploitable agents: against Softmax PG with the entropy bonus, the learned BR recovers only 62--71\% of the exact value, although the absolute gap is under \$0.02 per hand, and against Solly-A in the base game it recovers 68\%. The learned BR is therefore a reliable instrument for ranking training recipes, whose differences are large, but it understates the exploitability of strong agents by up to about a third, so the BR numbers we report for the full game should be read as lower bounds.

\end{document}